%% file: main.tex
\ifdefined\XeTeXversion\else
  \ifdefined\pdfoutput\pdfoutput=1\fi
\fi
\documentclass[10pt, logo, onecolumn, copyright]{nv}

\input{preamble}

\title{Native Compressed Attention: Trainable Attention with Non-Uniform KV Compression}
\correspondingauthor{Corresponding author: Yaosheng Fu (\href{mailto:yfu@nvidia.com}{yfu@nvidia.com})}
\author{%
\vspace{-1.5em}
\centering
\fontsize{10pt}{18pt}\selectfont
Yaosheng Fu
\\
\vspace{2.5mm}
{\normalsize
NVIDIA
}
}

\input{sections/abstract}

\begin{document}
\maketitle

\begin{figure}[H]
\centering
\includegraphics[width=\textwidth]{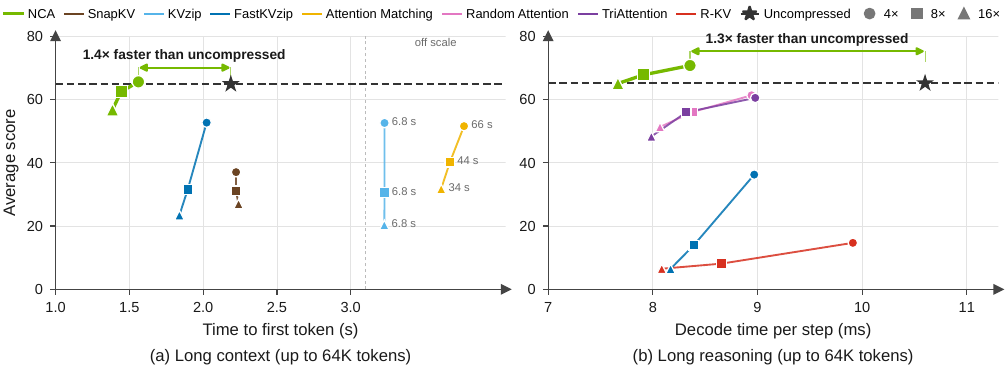}
\caption{\textbf{\method\ improves the accuracy--speed trade-off among the evaluated KV compression methods.} We compare \method\ against existing KV compression methods \textbf{(a)}~on long-context benchmarks, by average score and time to first token for a 64K-token prompt, and \textbf{(b)}~on long-reasoning benchmarks, by average score and decode time per step at 64K generated tokens after a 1K-token prompt, on Qwen3.5-4B at batch 4 on a single H100. At every ratio from 4$\times$ to 16$\times$, \method\ is the fastest and most accurate compressed method among those evaluated.}
\label{fig:teaser}
\end{figure}

\input{sections/introduction}
\input{sections/rethinking}
\input{sections/method}
\input{sections/experiments}
\input{sections/related_work}
\input{sections/conclusion}

{
  \small
  \bibliographystyle{unsrtnat}
  \bibliography{refs}
}

\newpage
\appendix
\onecolumn
\input{sections/appendix}

\end{document}

%% file: preamble.tex
\usepackage[square,sort,comma,numbers]{natbib}
\usepackage{xspace}
\usepackage{bm}
\usepackage{multirow}
\usepackage{placeins}
\usepackage{float}
\usepackage[ruled,vlined,linesnumbered]{algorithm2e}
\usepackage{tikz}
\usetikzlibrary{arrows.meta,positioning,calc,fit,backgrounds}

\hypersetup{
  colorlinks=true,
  urlcolor=nvidiagreen,
  citecolor=nvidiagreen,
  linkcolor=nvidiagreen,
}

\titlespacing*{\paragraph}{0pt}{1.5ex plus 2pt minus 1pt}{1em}

\newcommand{\method}{NCA}
\newcommand{\methodfull}{Native Compressed Attention}

%% file: sections/abstract.tex
\begin{abstract}
\textbf{Abstract:} As agentic workloads demand ever longer contexts, the KV cache has become a major bottleneck in serving, since its memory limits how many requests a GPU can serve and how many earlier prompts stay cached for reuse. Training-free KV compression shrinks the KV cache of an existing model without adapting the model to it, while DeepSeek's Compressed Sparse Attention was introduced in models pretrained with compressed attention. We introduce \methodfull\ (\method), a trainable attention mechanism that enables existing models, through short fine-tuning, to attend over a chunkwise-compressed KV cache in both prefill and decode. Based on the observation that a small subset of KV tokens and attention heads carries most of the measured importance, \method\ adopts non-uniform compression in two ways. Across tokens, a learned scorer retains the important tokens of each chunk individually as anchors and merges the remainder into block summaries. Across attention heads, each head receives its own anchor budget according to its measured sensitivity to compression. We apply \method\ to three 4B models, Qwen3-4B-Instruct-2507 (full attention), Qwen3.5-4B (hybrid with Gated DeltaNet) and Nemotron-3-Nano-4B (hybrid with Mamba2), with 2,000 training steps and 0.2--1.4\% extra parameters each. On average across long-context and long-reasoning benchmarks, \method\ achieves scores comparable to the uncompressed model at 4--8$\times$ compression on all three models, while substantially outperforming existing KV compression methods in most settings. On Qwen3.5-4B with 4$\times$ compression, measured prefill and decode timings yield an estimated throughput gain of up to 3.5$\times$ under static batching, combining faster attention with a larger batch in memory.\looseness=-1

\end{abstract}

%% file: sections/introduction.tex
\section{Introduction}
\label{sec:intro}

The demand for longer contexts keeps growing, especially in the agentic era, where multi-turn agents accumulate tool results and their own reasoning across turns~\citep{zhuang2025agenticlu,wang2025loongrl,yang2024sweagent,wang2025openhands}. Since full-attention layers store a key and value for every context token in the key--value (KV) cache, the GPU memory that the KV cache occupies has become a major bottleneck in serving. It limits how many requests a GPU can serve at once and how many KV caches of earlier prompts can be kept for prompt caching. Smaller caches let more earlier prompts and turns remain on the GPU for reuse, reducing transfers from offloaded caches or recomputation. A larger KV cache also slows dense decoding, since each query reads the full cache. Reducing the size of the KV cache per token therefore improves serving capacity, GPU-resident cache reuse and decode speed.

Compressed attention, such as Compressed Sparse Attention (CSA) in DeepSeek-V4 and CSA2 in DeepSeek-V4.1~\citep{deepseekai2026deepseekv4,deepseekai2026deepseekv41}, alleviates this bottleneck by storing far fewer KV entries. These mechanisms were introduced in models pretrained with compressed attention. Sparse attention~\citep{yuan2025nsa,lu2025moba,deepseekai2025deepseekv32} reduces the attention reads of each query, but it still stores every KV entry and often also requires training from scratch. Training-free KV compression~\citep{li2024snapkv,kim2025kvzip,zweiger2026attentionmatching,cai2025rkv,mao2026triattention,wang2026randomattention,behnam2025rocketkv,jegou2026kvzap} applies directly to existing models and shrinks the KV cache, but it changes what the model reads without adapting the model to it. We find that this mismatch costs the most on hybrid-attention models, whose few attention layers handle most of the long-range retrieval. Moreover, most training-free methods compress either the prompt or the generated tokens, but not both, whereas a multi-turn agent grows its KV cache in both phases. Among trained methods, Dynamic Memory Compression~\citep{nawrot2024dmc} and Dynamic Memory Sparsification~\citep{lancucki2025dms} do apply to existing models, but they decide for each token whether to merge or evict it, so the size of the KV cache depends on these decisions and is not known in advance.

We propose \methodfull\ (\method), a trainable attention mechanism that enables existing models, through short fine-tuning, to attend over a chunkwise-compressed KV cache in both prefill and decode. \method\ is \emph{native} in the sense that compression is part of the model, learned during fine-tuning and applied in the same way in prefill and decode, so the model is fine-tuned on the same kind of KV cache it reads at inference. Its KV cache has the same three parts as the attention of Native Sparse Attention (NSA)~\citep{yuan2025nsa}, namely compressed summaries, selected tokens and a recent window. NSA uses them to choose what each query \emph{reads} from a full KV cache, whereas \method\ uses them to choose what the KV cache \emph{stores}, so memory shrinks together with the attention computation. Unlike compressed attention adopted during pretraining, \method\ applies to models that are already trained with full or hybrid attention.

Two observations on existing models determine how the KV cache is compressed in \method. A select few attention heads account for the majority of the measured cost of compression, and within a chunk, a small subset of the tokens carries a disproportionate share of the importance. Rather than merging all tokens uniformly like DeepSeek CSA, \method\ therefore allocates its KV cache non-uniformly. Within each chunk, a learned scorer retains important tokens individually as \emph{anchors} and merges the remaining tokens into block summaries, and each attention head receives an anchor budget calibrated to its sensitivity to compression. These fixed budgets bound the compressed cache size in advance, enabling static buffer allocation, memory savings and faster prefill and decode.

We apply \method\ to three 4B models, Qwen3-4B-Instruct-2507 (full attention), Qwen3.5-4B (hybrid with Gated DeltaNet) and Nemotron-3-Nano-4B (hybrid with Mamba2), with 2,000 training steps each and only 0.2--1.4\% added parameters. On average across long-context and long-reasoning benchmarks, \method\ achieves scores comparable to the uncompressed model at 4--8$\times$ compression on all three models. At the same compression ratio, it substantially outperforms existing KV compression methods in most settings. It also outperforms a DeepSeek CSA-style uniform merging variant trained with the same recipe, by a margin that grows with the compression ratio. On Qwen3.5-4B with 4$\times$ compression, measured prefill and decode timings yield an estimated throughput gain of up to 3.5$\times$ under static batching, combining faster attention with a larger batch in memory. Figure~\ref{fig:teaser} shows an improved accuracy--speed trade-off among the evaluated methods.

%% file: sections/rethinking.tex
\section{Rethinking KV Compression for Existing Models}
\label{sec:rethinking}

In this section, we examine training-free KV compression on existing models. We first ask whether compressing a single phase is enough for multi-turn agents. We then use KVzip~\citep{kim2025kvzip}, one of the state-of-the-art methods, to study how compression without training affects full-attention and hybrid-attention models, and what a compressed cache should keep.

\subsection{Compressing a single phase is not enough}
\label{sec:single_phase}

\begin{figure}[t]
\centering
\begin{minipage}[b]{0.39\textwidth}
  \centering
  \includegraphics[width=\linewidth]{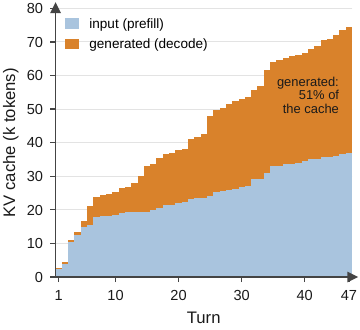}
  \par\small (a)
\end{minipage}\hfill
\begin{minipage}[b]{0.58\textwidth}
  \centering
  \includegraphics[width=\linewidth]{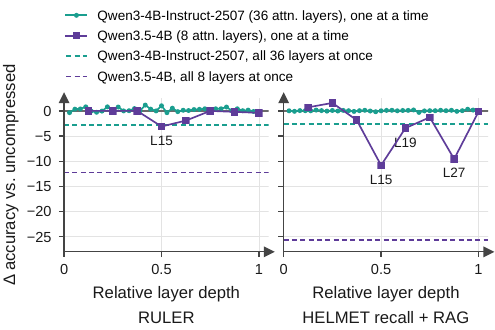}
  \par\small (b)
\end{minipage}
\caption{\textbf{(a) An agent's cache grows in both phases.} Cumulative input and generated tokens after each turn of a median-length reasoning-agent session from Open-SWE-Traces. \textbf{(b) Compressing one or all layers: full attention vs.\ hybrid.} Accuracy change when one attention layer is compressed 4$\times$ by KVzip, against the layer's relative depth, on RULER at 64K (left) and HELMET recall and RAG (right). The dashed lines show all attention layers of a model compressed at once, each keeping the same fraction of its cache.}
\label{fig:agent}
\end{figure}

Prompt compression~\citep{li2024snapkv,kim2025kvzip} shrinks the cache after prefill but keeps every generated token, whereas decode compression~\citep{cai2025rkv,mao2026triattention,wang2026randomattention} evicts tokens only during decoding, so the prompt is always prefilled in full. A multi-turn agent does not fit either setting. Each turn reads new input and then generates reasoning and an action, and all of it becomes part of the next turn's prompt. Figure~\ref{fig:agent}a plots a typical session from public agent logs~\citep{nvidia2026openswetraces}, in which both kinds of tokens grow at every turn. Keeping the cache compressed throughout a session therefore requires compressing in both prefill and decode.

\subsection{Compressing without training hurts hybrid-attention models}
\label{sec:untrained}

Hybrid-attention models replace most attention layers with layers that keep a fixed-size state, such as Mamba2~\citep{dao2024mamba2} or Gated DeltaNet~\citep{yang2025gateddeltanet}, so only a few attention layers handle long-range retrieval. Training-free compression changes what these layers read without adapting the model to it, and in a hybrid-attention model the resulting error is concentrated in a few layers instead of being spread across many. We confirm this in Figure~\ref{fig:agent}b by applying KVzip to one attention layer at a time while the other layers stay uncompressed. For reference, we also compress all layers at once, with every layer keeping the same fraction of its cache. On Qwen3-4B-Instruct-2507 with full attention, no single layer stands out, and even compressing all 36 layers at once costs less than 3 points on either benchmark. On Qwen3.5-4B with hybrid attention, compressing one layer alone costs up to 3 points on RULER and 11 points on the recall and retrieval-augmented generation (RAG) tasks of HELMET, and compressing all eight attention layers at once costs 12 and 26 points on RULER and HELMET (recall and RAG), respectively. The full benchmark results in Section~\ref{sec:longctx} show the same pattern, and training the model on the compressed cache removes this mismatch.

\begin{figure}[t]
\centering
\begin{minipage}[t]{0.49\textwidth}
  \centering
  \includegraphics[width=\linewidth]{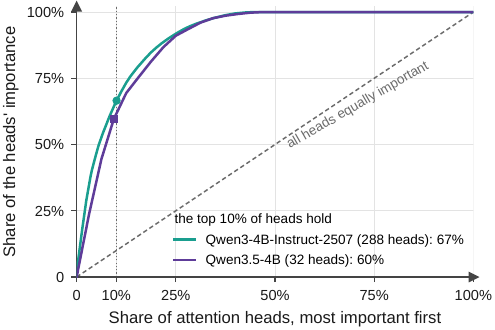}
  \par\small (a)
\end{minipage}\hfill
\begin{minipage}[t]{0.49\textwidth}
  \centering
  \includegraphics[width=\linewidth]{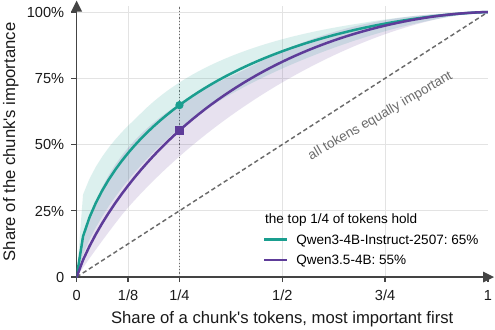}
  \par\small (b)
\end{minipage}
\caption{\textbf{Importance is concentrated in a few heads and tokens.} \textbf{(a)} Share of the attention heads' importance held by the most important heads, where a head's importance is the positive part of its estimated negative log-likelihood (NLL) cost at anchor share 0 under the globally rescaled calibration proxy. \textbf{(b)} Share of a chunk's KVzip importance held by its most important tokens, averaged over chunks and heads, with the range over layers shaded. On the dashed diagonals, all heads or all tokens would count equally.}
\label{fig:concentration}
\end{figure}

\subsection{What a compressed cache should keep}
\label{sec:concentration}

If the model is trained on a compressed cache, the remaining question is how to spend its memory. Figure~\ref{fig:concentration} shows that compression does not affect all heads and tokens equally. Across heads, we measure importance as the positive part of the change in negative log-likelihood (NLL) when a head loses its anchors, using the calibration proxy of Section~\ref{sec:budgets}. The proxy rescales anchor quotas across heads to preserve the total budget; negative costs are clipped to zero only for this concentration plot. On both Qwen3-4B-Instruct-2507 and Qwen3.5-4B, the top 10\% of heads hold 60--67\% of the importance, while most heads have almost none. Across tokens, we score importance with KVzip, which rates each token by the maximum attention it receives when the model repeats the context. Within a chunk, the top quarter of the tokens holds 55--65\% of the importance. PyramidKV~\citep{cai2024pyramidkv} and Ada-KV~\citep{feng2024adakv} report similar findings. A uniform budget therefore spends memory on heads and tokens that need little of it, while uniform merging averages the few important tokens with the rest.

These findings suggest three design principles. A desirable compression method for existing models would (1) compress both prefill and decode, so that the whole cache stays compressed over long generations and multi-turn sessions, (2) train the model on the compressed cache, since training-free compression is costly on hybrid-attention models, and (3) allocate memory non-uniformly, keeping the few important tokens as individual entries and giving larger budgets to sensitive heads.

%% file: sections/method.tex
\section{Native Compressed Attention}
\label{sec:method}

\method\ follows the three design principles of Section~\ref{sec:rethinking}. Each attention layer reads a chunkwise-compressed KV cache. A learned scorer keeps the important tokens of each chunk as individual anchors, the remaining tokens are merged into summaries, and each head has a budget calibrated to its sensitivity. The same rule compresses the cache in prefill and decode, so the cache stays consistently compressed across both phases, even in multi-turn sessions. Since the per-head budgets are fixed, the cache capacity can be determined in advance, which lets decode run on static buffers. For a given compression ratio, an existing model can be equipped with \method\ through two short training stages. A warm-up stage trains only \method's new parameters with the original model frozen, and a compressed-training stage then adapts the whole model to the compressed cache.

\subsection{Overview}
\label{sec:framework}

\begin{figure}[t]
\centering
\includegraphics[width=\textwidth]{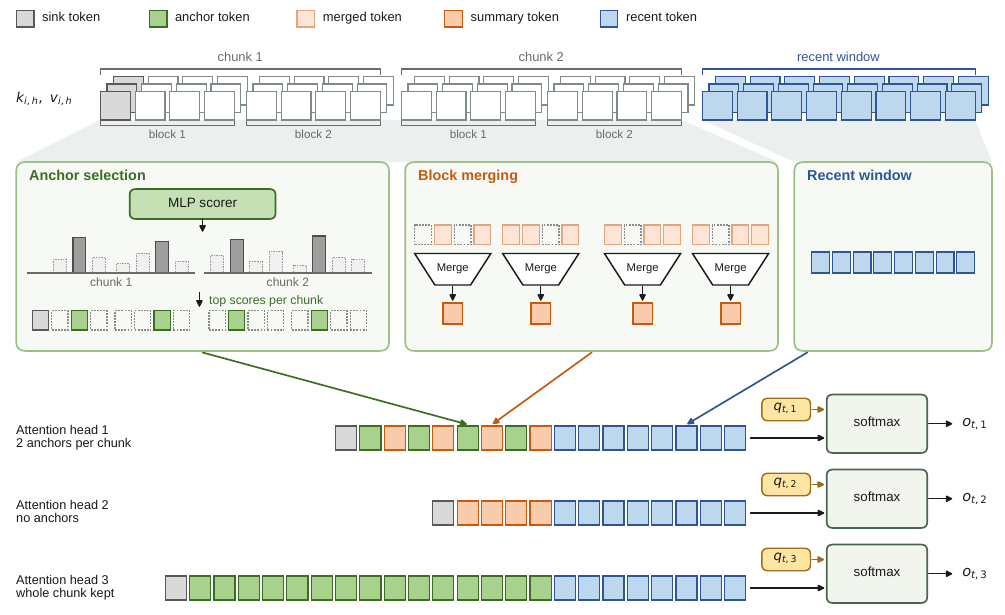}
\caption{\textbf{\method\ architecture.} For each attention head, an MLP scorer keeps the highest-scoring tokens of each chunk as anchors, and the remaining tokens of each block are merged into one summary token. The sinks and the recent window stay uncompressed. Heads keep different numbers of anchors, so their caches differ in size, and each head $h$ attends to its own cache with its own query $q_{t,h}$, as in Equation~\eqref{eq:read}. The example uses $C{=}W{=}8$, $B{=}4$ and one sink.}
\label{fig:arch}
\end{figure}

As illustrated in Figure~\ref{fig:arch}, \method\ partitions the sequence into chunks of $C$ tokens and compresses each chunk once it is complete. For every compressed chunk and attention head $h$, a learned scorer with a two-layer MLP selects $a_h$ tokens whose keys and values are retained individually as \emph{anchors}. Under grouped-query attention, the query heads that share a key--value head also share its compressed cache, so an attention head here means one key--value head together with its query heads. The chunk is further divided into blocks of $B$ tokens, and the remaining tokens of each block are merged into a single \emph{summary token}. A summary token consists of a key and a value and has no query or hidden state of its own. Let $\alpha$ be the nominal compression ratio ($\alpha{=}4$ for 4$\times$ compression), with a budget of $C/\alpha$ entries per head on average for each compressed chunk, counting both anchors and summary tokens. Head $h$ has an anchor budget $a_h = \mathrm{round}(s_h C/\alpha)$ per chunk, where its share $s_h$ is its number of anchors relative to this budget. A share of 0 keeps no anchors, and a share of $\alpha$ keeps the whole chunk as anchors, in which case no summary tokens are generated. In addition, a recent window of up to $W$ tokens before the current one is always read uncompressed, and the first $n_s$ tokens are retained as attention sinks~\citep{xiao2024streamingllm}.

For a query at position $t$, each head reads its own compressed cache: the sinks, the anchors and summary tokens of earlier chunks, and the uncompressed recent window. From here on, we write the equations for one attention head and omit its index $h$, except in the per-head quantities $a_h$ and $s_h$. Throughout, $t$ denotes the position of a query and $i$ a token in its cache. Let $K_t$ and $V_t$ stack the keys and values of the entries that the head reads. All of them share one softmax,
\begin{equation}
o_t = \operatorname{softmax}\!\Big(\frac{q_t K_t^\top}{\sqrt{d}} + \beta_t\Big)\, V_t,
\label{eq:read}
\end{equation}
where $q_t$ and $o_t$ are the head's query and output at position $t$, $d$ is the head dimension, and $\beta_t$ holds the bias of each entry, which is zero except for summary tokens, whose bias is given in Equation~\eqref{eq:bias}. An anchor becomes visible once its token has left the recent window, and a summary token once its whole block has left.

The shares are constrained so that the heads meet the nominal budget of $C/\alpha$ entries per chunk on average, as detailed in Appendix~\ref{app:calibration}. Blocks without remaining tokens need no summary, so the number of valid compressed entries can be below this budget. The sinks and the recent window are not counted in it. They add about $n_s + W$ entries per head, a small constant overhead that does not grow with the sequence length.

\subsection{Algorithm}
\label{sec:algorithm}

\paragraph{Anchor selection.}
Anchors keep a separate key and value for each of the few tokens that later queries need individually. The MLP scorer projects the layer input $x_i$ of each token $i$ to one score $z_i$ per head. In each compressed chunk, head $h$ keeps up to $a_h$ of the highest-scoring non-sink tokens as anchors. Because the selection does not depend on any query, a chunk's anchors are fixed once it is compressed and are never evicted afterwards.

\paragraph{Summary tokens.}
Summary tokens keep a coarse record of all other tokens, so every token still contributes to an entry of the cache. Each chunk is divided into $C/B$ blocks of $B$ consecutive tokens, so that each summary token covers a short contiguous span. Let $\mathcal{R}_j$ be the tokens of block $j$ that are neither anchors nor sinks. They are merged into one summary token, which we denote by $\sigma$, with weights derived from the same scores $z_i$ that select the anchors:
\begin{equation}
w_i = \operatorname*{softmax}_{i \in \mathcal{R}_j}\big(g\, z_i + \pi_i\big), \qquad
k_{\sigma} = \sum_{i\in\mathcal{R}_j} w_i\, k_i, \qquad
v_{\sigma} = \sum_{i\in\mathcal{R}_j} w_i\, v_i,
\label{eq:summary}
\end{equation}
where $k_i$ and $v_i$ are the key and value of token $i$, $g$ is a learned scale, and $\pi_i$ is a learned bias for the position of token $i$ within its block. The merged key then receives the model's own key normalization and position encoding, where the model has them, as described in Appendix~\ref{app:algorithms}. The bias of the summary token $\sigma$ in Equation~\eqref{eq:read} is
\begin{equation}
\beta_{\sigma} = \ln|\mathcal{R}_j| + b_{\sigma},
\label{eq:bias}
\end{equation}
where $\ln|\mathcal{R}_j|$ lets one summary stand in for the attention weight of the $|\mathcal{R}_j|$ tokens it replaces, and $b_\sigma$ is a fixed negative offset plus a small learned term. The negative offset gives the summary tokens a minimal softmax weight at initialization, when the learned term is zero, so that the model learns to rely on them gradually. If every token of a block is an anchor or a sink, $\mathcal{R}_j$ is empty and the block has no summary token.

\paragraph{Recent window and compression schedule.}
The recent window gives every query an exact view of its local context. With $W{=}C$, a chunk becomes complete and is compressed just before its first token leaves the recent window, and it is not compressed again afterwards. All tokens inside the window are therefore read uncompressed, and all tokens beyond it have already been compressed. The one exception is the block that is crossing the edge of the window. Its merged tokens that have already left the window are not read until the last token of the block has left and the summary token becomes visible, which takes at most $B{-}1$ steps. Training, prefill and decode all follow this schedule, so every query at inference reads the same kind of cache the model was trained on.

\paragraph{K/V LoRAs.}
The original model's keys and values were not trained to be read as anchors or merged into summaries. We therefore add two LoRAs~\citep{hu2022lora} to the projection weights that map the layer input to keys and values, one applied to anchors and the other to merged tokens. All other tokens, namely the sinks and the tokens in the recent window, keep the model's original keys and values. As is standard, both LoRAs are zero at initialization, so training starts from the original model's keys and values.

\paragraph{Kernel implementation.}
We implement Equation~\eqref{eq:read} as fused Triton~\citep{tillet2019triton} kernels that scan the three parts of a head's cache, namely the anchors, the summary tokens with their bias and the recent window, directly from their separate buffers in one online softmax~\citep{dao2022flashattention}. Prefill and training share the same forward kernel for all queries of a sequence, and training adds backward kernels. Decode uses a separate kernel for the single new query of each sequence. Each kernel covers all heads of a layer in one launch, where each head scans only its own entries, so a head with a smaller budget reads fewer keys. The compression itself, namely the scorer, the LoRAs, the anchor selection and the merging, runs as standard PyTorch operations. Fusing these operations into a kernel as well could further reduce the compression time, which we do not pursue in this paper because this cost is already small at long contexts. Appendix~\ref{app:algorithms} gives the pseudocode.

\subsection{Per-head budgets}
\label{sec:budgets}

Each attention head $h$ has its own share $s_h$, so that the heads that compression hurts most keep more anchors and the other heads keep fewer, at the same average budget. The shares are computed once for each compression ratio, on the original model before any training, and stay fixed afterwards. The calibration follows the head-budget calibration of Attention Matching~\citep{zweiger2026attentionmatching}, which we adapt to anchors and summary tokens. The calibration process contains two steps: First, for each head, we vary its share with the other shares fixed at 1, rescale the resulting anchor quotas to a common total budget, and measure the change in NLL of the original model's own answers to questions about long documents. This gives an estimated cost for every share of that head. Second, a swap search assigns one share to each head so that the sum of these costs is smallest while the mean share meets the budget, with the full procedure given in Appendix~\ref{app:calibration}.

\begin{figure}[t]
\centering
\includegraphics[width=\textwidth]{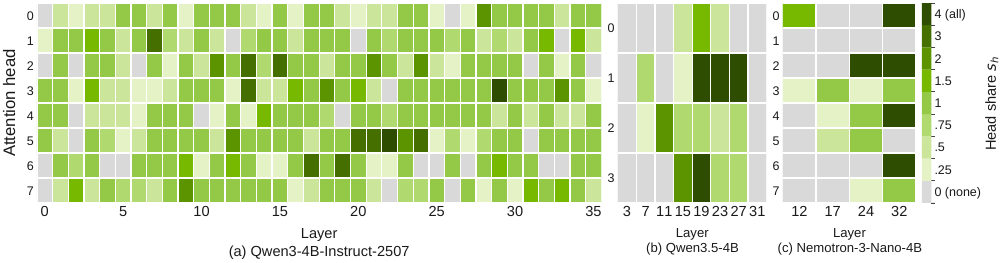}
\caption{\textbf{Per-head budgets at 4$\times$ compression.} Share $s_h$ of every attention head in every attention layer. A head with share 0 reads only summary tokens and the recent window, and a head with share $\alpha{=}4$ keeps the whole chunk. The calibration assigns a share of 0 to 44--50\% of the heads of the hybrid-attention models, compared with 9\% on Qwen3-4B-Instruct-2507.}
\label{fig:layouts}
\end{figure}

The resulting shares in Figure~\ref{fig:layouts} are far from uniform. At 4$\times$ compression, the calibration assigns a share of 0 to 44--50\% of the attention heads of the hybrid-attention models, compared with 9\% on Qwen3-4B-Instruct-2507. These heads rely only on summary tokens and the recent window, while a few heads keep every token. Most of the budget goes to the middle and later attention layers, and on Qwen3.5-4B the first and last attention layers receive no anchors at all. Heads with share 0 resemble the streaming heads of DuoAttention~\citep{xiao2025duoattention}, except that they still read summaries of the entire history.

\subsection{Training}
\label{sec:training}

\method\ converts a pretrained model in two stages, analogous to the warm-up and sparse-training stages of DeepSeek Sparse Attention (DSA)~\citep{deepseekai2025deepseekv32}. Both stages distill from the original model, which reads its full KV cache. More details are given in Appendix~\ref{app:training}.

\paragraph{Warm-up.}
We first use a warm-up stage to train the new \method\ parameters, namely the scorer, the merging weights, the summary bias and the LoRAs. In this stage, the model already reads the compressed cache, and all of its original parameters are frozen. The training data are general pretraining text. A distillation loss~\citep{hinton2015distilling} aligns the model's prediction at every position $t$ with that of the original model:
\begin{equation}
\mathcal{L}_{\mathrm{KD}} = \frac{1}{T}\sum_{t=1}^{T} D_{\mathrm{KL}}\big(p_t \,\big\|\, \hat{p}_t\big),
\label{eq:kd}
\end{equation}
where $p_t$ and $\hat{p}_t$ are the next-token distributions of the original model and of the compressed model, and $T$ is the sequence length. Since top-$k$ selection provides no gradient, this loss reaches the scorer only through the merging weights of Equation~\eqref{eq:summary}. A second loss therefore trains the scorer directly, by aligning its scores $z_i$ with each token's importance $u_i$ on the original model, measured by KVzip+~\citep{jegou2026kvzap}, a variant of KVzip~\citep{kim2025kvzip}:
\begin{equation}
\mathcal{L}_{\mathrm{S}} = \tau^2\, D_{\mathrm{KL}}\Big(\operatorname*{softmax}_{i}\big(\log u_i/\tau\big) \,\Big\|\, \operatorname*{softmax}_{i}\big(z_i/\tau\big)\Big),
\label{eq:scorer}
\end{equation}
where both softmaxes run over the tokens of a sequence, $\tau$ is a temperature, the factor $\tau^2$ keeps the gradient scale independent of $\tau$~\citep{hinton2015distilling}, and the loss is averaged over attention heads and layers. The warm-up minimizes $\mathcal{L}_{\mathrm{KD}} + \mathcal{L}_{\mathrm{S}}$. In our experiments, we use a learning rate of $10^{-3}$ and train for 1,000 steps, with each step consisting of 128 sequences of 16K tokens, for 2.1B tokens in total.

\paragraph{Compressed training.}
Following the warm-up, we optimize all model parameters with a supervised fine-tuning (SFT) loss. This adapts the original model weights to the compressed cache while preserving the model's instruction-following and reasoning abilities. All training data in this stage are SFT conversations, in which only the assistant's responses are supervised. Most of them are general conversations and question answering over long documents, and a small share are synthetic long-context tasks. For reasoning models, the data additionally include reasoning traces. On the supervised tokens, the loss combines distillation from the original model with cross-entropy:
\begin{equation}
\mathcal{L}_{\mathrm{SFT}} = \mathcal{L}_{\mathrm{KD}} + \mathcal{L}_{\mathrm{CE}}, \quad
\mathcal{L}_{\mathrm{KD}} = \frac{1}{|\mathcal{Y}|}\sum_{t\in\mathcal{Y}} D_{\mathrm{KL}}\big(p_t \,\big\|\, \hat{p}_t\big), \quad
\mathcal{L}_{\mathrm{CE}} = -\frac{1}{|\mathcal{Y}|}\sum_{t\in\mathcal{Y}} \log \hat{p}_t(y_t),
\label{eq:sft}
\end{equation}
where $\mathcal{Y}$ is the set of positions that predict a token of an assistant response, including its reasoning trace if any, $y_t$ is the target token at position $t$, and $\mathcal{L}_{\mathrm{CE}}$ is the standard next-token cross-entropy loss. Here $\mathcal{L}_{\mathrm{KD}}$ is the distillation loss of Equation~\eqref{eq:kd} averaged over $\mathcal{Y}$ instead of every position. We use a learning rate of $10^{-5}$ and train for 1,000 steps, with each step consisting of 32 sequences of 64K tokens, for 2.1B tokens in total.

%% file: sections/experiments.tex
\section{Experiments}
\label{sec:experiments}

We evaluate \method\ along three dimensions: (1) accuracy on long-context and long-reasoning benchmarks, compared with the uncompressed models and existing KV compression methods under the same compression ratio, (2) efficiency, assessed by measured attention time and estimated throughput under static batching, and (3) an ablation study of its non-uniform compression against uniform compression variants.

\subsection{Experimental setup}
\label{sec:setup}

We apply \method\ to the three 4B models in Table~\ref{tab:models}, which have different attention designs. Qwen3-4B-Instruct-2507~\citep{qwen2025qwen3instruct2507,yang2025qwen3} uses full attention in every layer, Qwen3.5-4B~\citep{qwen2026qwen35} interleaves full attention with Gated DeltaNet layers~\citep{yang2025gateddeltanet}, and Nemotron-3-Nano-4B~\citep{nvidia2026nemotron3nano4b} places only four full-attention layers among Mamba2 layers~\citep{dao2024mamba2}. One configuration is shared by all models, with 1,024-token chunks, a 1,024-token recent window and 32-token blocks, and each model is trained separately at 4$\times$, 8$\times$ and 16$\times$ compression, as detailed in Appendix~\ref{app:training}.

\begin{table}[!ht]
\centering
\small
\setlength{\tabcolsep}{4pt}
\caption{Model configurations. Percentages are relative to the model's parameters.}
\label{tab:models}
\begin{tabular}{llcccr}
\toprule
Model & Attention & \shortstack{Layers\\(full attention)} & \shortstack{Query /\\attention heads} & \shortstack{Head\\dim} & \shortstack{\method\\params} \\
\midrule
Qwen3-4B-Instruct-2507 & Full & 36 (36) & 32 / 8 & 128 & 56.4M (1.40\%) \\
Qwen3.5-4B & Hybrid with Gated DeltaNet & 32 (8) & 16 / 4 & 256 & 12.4M (0.30\%) \\
Nemotron-3-Nano-4B & Hybrid with Mamba2 & 42 (4) & 40 / 8 & 128 & 7.6M (0.19\%) \\
\bottomrule
\end{tabular}
\end{table}

Long-context accuracy is measured on RULER~\citep{hsieh2024ruler}, HELMET~\citep{yen2025helmet} and LongBench~\citep{bai2024longbench}, and long reasoning on AIME 2024 and 2025 (reported together as AIME), MATH-500~\citep{hendrycks2021math,lightman2023letsverify} and LiveCodeBench v6 (LCB)~\citep{jain2024livecodebench}, both at up to 64K tokens. Qwen3-4B-Instruct-2507 has no thinking mode and is evaluated on long context only. We compare against seven existing KV compression methods under the same compression ratios as \method. SnapKV~\citep{li2024snapkv}, KVzip~\citep{kim2025kvzip} and Attention Matching~\citep{zweiger2026attentionmatching} compress the prompt on the long-context benchmarks following the query-agnostic protocol of KVzip, and Random Attention~\citep{wang2026randomattention}, TriAttention~\citep{mao2026triattention} and R-KV~\citep{cai2025rkv} compress during decoding on the long-reasoning benchmarks. FastKVzip~\citep{kim2026fastkvzip} supports both settings and is evaluated on both. Appendices~\ref{app:eval} and~\ref{app:baselines} give the evaluation and baseline settings.

\subsection{Accuracy}
\label{sec:accuracy}

We evaluate all methods at 4$\times$, 8$\times$ and 16$\times$ compression. The baselines are applied to the original models, whereas \method\ fine-tunes the model as part of the method. To separate the effect of this fine-tuning from that of compression, Appendix~\ref{sec:dense_control} compares \method\ with the original models fine-tuned without compression. Appendix~\ref{app:pertask} gives the per-benchmark results.

\subsubsection{Long context}
\label{sec:longctx}

\begin{figure}[t]
\centering
\includegraphics[width=\textwidth]{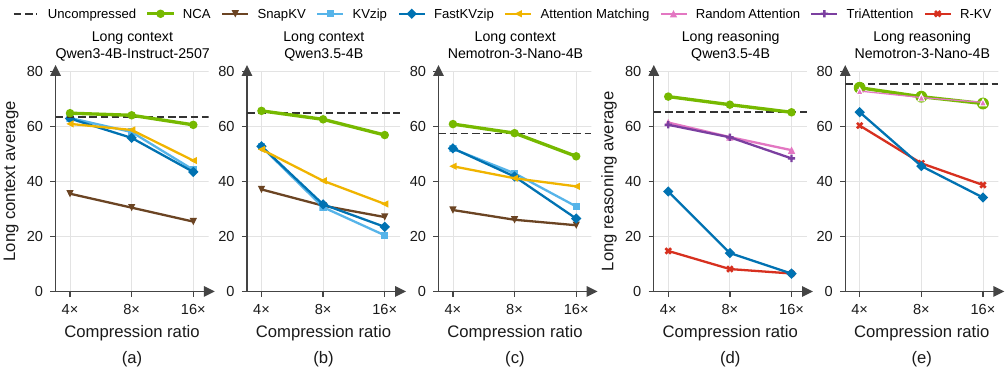}
\caption{\textbf{Accuracy score vs.\ compression ratio.} \textbf{(a--c)} Long context: average of RULER, HELMET and LongBench. \textbf{(d--e)} Long reasoning: average of AIME, MATH-500 and LiveCodeBench. Both settings use up to 64K tokens. \method\ matches or surpasses all other compression methods in every panel. It also stays close to the uncompressed model at 4$\times$ and 8$\times$ compression. TriAttention requires rotary position embeddings (RoPE), which Nemotron-3-Nano-4B lacks.}
\label{fig:main}
\vspace{5pt}
\end{figure}

In Figure~\ref{fig:main}a--c, \method\ is the best compressed method at every ratio on all three models. At 4$\times$ compression, averaged over the three models and benchmarks, it scores 63.7, against 55.8 for the strongest baselines, KVzip and FastKVzip, and 61.8 for the uncompressed model. The baselines lose far more accuracy on the hybrid-attention models than on the full-attention model, where KVzip matches the uncompressed model at 4$\times$ compression. On the hybrid-attention models, every baseline falls at least 5 points below the uncompressed model at 4$\times$ compression, whereas \method\ matches or exceeds it.

The gap between \method\ and the baselines widens as the ratio grows. From 4$\times$ to 16$\times$, \method's lead over the strongest baseline grows on all three models, for example from 1.7 to 13.0 points on Qwen3-4B-Instruct-2507. \method\ itself loses little on this full-attention model, staying within 3 points of the uncompressed model at 16$\times$ compression. On the two hybrid-attention models, Qwen3.5-4B and Nemotron-3-Nano-4B, it loses about 8 points, consistent with their few attention layers handling long-range retrieval.

\subsubsection{Long reasoning}
\label{sec:longgen}

Figure~\ref{fig:main}d--e shows that \method\ outperforms every baseline on Qwen3.5-4B and matches the best one on Nemotron-3-Nano-4B. At 4$\times$ compression, averaged over both models and three benchmarks, it scores 72.4, against 67.1 for the strongest baseline, Random Attention, and 70.2 for the uncompressed model.

On Qwen3.5-4B, \method\ scores above the uncompressed model at 4$\times$ and 8$\times$ compression and matches it at 16$\times$ compression, where Random Attention and TriAttention fall 14--17 points below it. R-KV and FastKVzip compress the whole cache, including the prompt, and score far below the other methods on this model. For R-KV, Appendix~\ref{app:pertask} traces this to the problem statement, most of which it evicts. \method\ also compresses the whole cache, but avoids this loss because the model is fine-tuned on the compressed cache. On Nemotron-3-Nano-4B, Random Attention stays within about one point of \method\ at every ratio, likely because the model has only four attention layers, so its reasoning depends little on which KV entries are kept.

\subsubsection{Contexts longer than in training}
\label{sec:lengthgen}

Due to limited GPU resources and long-context training data, \method\ is trained on sequences of up to 64K tokens. Its accuracy on longer contexts therefore depends on how well the scorer and the model weights generalize beyond the training length. In Table~\ref{tab:lengthgen}, \method\ keeps its RULER accuracy at twice its training length and loses part of it at four times, whereas on HELMET its gap to the uncompressed model already widens at twice the training length. On Qwen3.5-4B, which supports 256K tokens, \method\ stays within 1.0 point of the uncompressed model on RULER up to 128K. On HELMET, it is within 2 points at 32K and 64K and 4.5 points lower at 128K. At 256K, RULER falls 5.1 points below the uncompressed model, with most of the loss on the hardest multi-key retrieval and QA tasks, as broken down in Appendix~\ref{app:detailed}. We expect that, by extending \method's training to sequences of up to 256K tokens with high-quality long-context SFT data, the accuracy gap beyond 64K can be reduced.

\begin{table}[!ht]
\centering
\small
\setlength{\tabcolsep}{5pt}
\caption{\textbf{Contexts longer than in training, on Qwen3.5-4B.} \method\ is trained at 4$\times$ compression on 64K-token sequences. HELMET's settings stop at 128K.}
\label{tab:lengthgen}
\begin{tabular}{lrrrrcrrr}
\toprule
 & \multicolumn{4}{c}{RULER} & & \multicolumn{3}{c}{HELMET} \\
\cmidrule{2-5} \cmidrule{7-9}
Method & 32K & 64K & 128K & 256K & & 32K & 64K & 128K \\
\midrule
Uncompressed & 96.46 & 96.31 & 94.87 & 94.33 & & 52.62 & 51.83 & 52.83 \\
\method & 95.92 & 95.35 & 95.01 & 89.26 & & 51.06 & 50.06 & 48.37 \\
\bottomrule
\end{tabular}
\vspace{5pt}
\end{table}

\subsection{Efficiency analysis}
\label{sec:efficiency}

\begin{figure}[t]
\centering
\includegraphics[width=\textwidth]{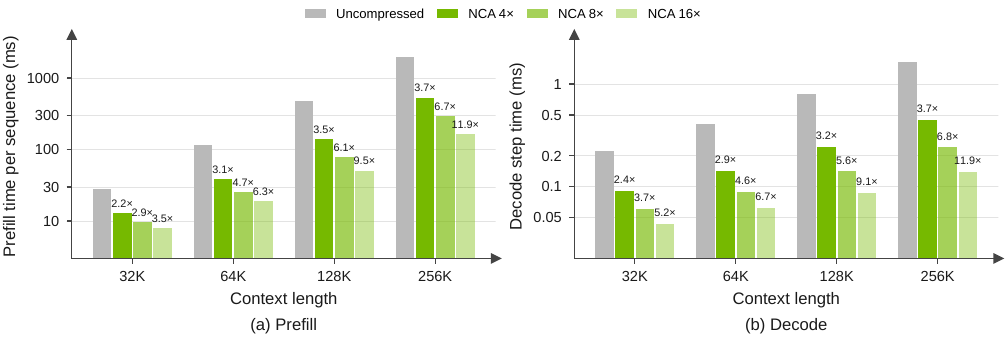}
\caption{\textbf{Attention time vs.\ context length on Qwen3.5-4B.} Time of one attention layer at batch 4 (log scale) for the uncompressed model and \method, whose time includes its compression components (scorer, LoRAs, selection and summary tokens). Every head uses the ratio's average budget. Labels give the speedup over the uncompressed model in \textbf{(a)} prefill and \textbf{(b)} decode, with compression cost amortized over the steps.}
\label{fig:attntime}
\end{figure}

\begin{figure}[t]
\centering
\includegraphics[width=\textwidth]{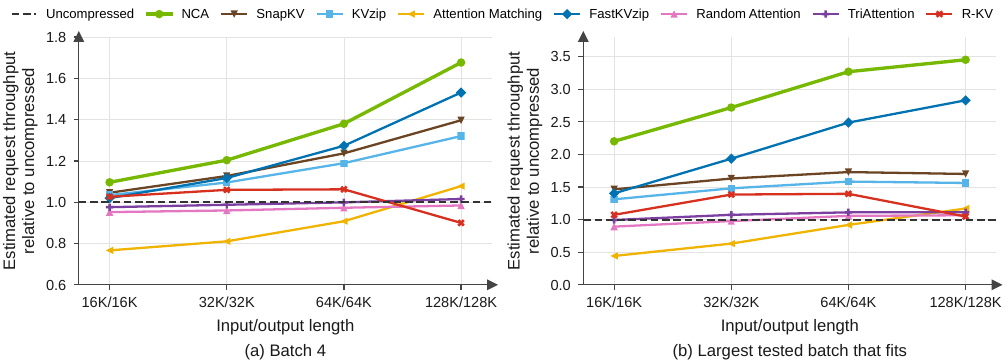}
\caption{\textbf{Estimated throughput under static batching on Qwen3.5-4B at 4$\times$ compression} on a single H100, with equal numbers of prompt and generated tokens per request. Request throughput relative to the uncompressed model (dashed) at the same length, \textbf{(a)} at batch 4 and \textbf{(b)} at the largest tested batch that fits in memory. Estimates combine measured prefill and sampled decode timings (Appendix~\ref{app:throughput}).}
\label{fig:e2e}
\end{figure}

We use Qwen3.5-4B for the efficiency analysis, since its hybrid attention resembles that of recent frontier models such as Kimi K3~\citep{kimiteam2026kimik3}, GLM-5.3-Flash~\citep{zai2026glm53flash} and Qwen3.8-Flash-Next~\citep{qiu2026qwen38next}. All timings and memory measurements use a single H100. For a fair comparison, the uncompressed model and all baselines use \method's attention kernels on their own caches, and every method runs its decode step as a CUDA graph. Figure~\ref{fig:e2e} times \method's trained checkpoints with their per-head budgets, whereas Figure~\ref{fig:attntime} gives every head the average budget.

\paragraph{Attention.}
In Figure~\ref{fig:attntime}, the attention speedup grows with the context length and the compression ratio. We time one attention layer at batch 4, and \method's time includes its compression components. At 256K, prefill and decode reach nearly the same speedup: 3.7$\times$, 6.7--6.8$\times$ and 11.9$\times$ at 4$\times$, 8$\times$ and 16$\times$ compression, respectively. Attention over the compressed KV cache is as efficient per entry as full attention, and the gap to the nominal ratio comes from the compression overhead. In prefill, this overhead is relatively large at short contexts and shrinks as the context grows, because the compression itself grows linearly with the context length whereas attention over the compressed KV cache grows quadratically. In decode, compression runs only when a chunk is complete, so its overhead is amortized over all steps within a chunk and stays small.

\paragraph{Throughput under static batching.}
To demonstrate the benefit of compressing consistently across prefill and decode, we estimate request throughput under static batching at 4$\times$ compression for requests with an equal number of prompt and generated tokens, from 16K each to 128K each. We combine measured prefill times with sampled decode timings using the calculation in Appendix~\ref{app:throughput}. SnapKV, KVzip and Attention Matching compress only the prompt. Random Attention, TriAttention and R-KV compress during decode, where the first two compress only the generated tokens and R-KV compresses the prompt as well. Only \method\ and FastKVzip compress during both prefill and decode. In Figure~\ref{fig:e2e}, \method\ has the highest request throughput at every length. At batch 4, its lead over the uncompressed model grows with length and reaches 1.7$\times$ at 128K. At the largest tested batch that fits in memory, compressing both phases lets \method\ hold up to 4$\times$ as many requests on one GPU as the uncompressed model. The estimated throughput reaches up to 3.5$\times$ the request throughput of the uncompressed model, and up to 1.5$\times$ that of the best baseline. The baselines that compress only the prompt or only the generated tokens leave the other half of each request's cache uncompressed, so they fit at most 1.6$\times$ as many requests. FastKVzip and R-KV compress the whole cache and fit about as many requests as \method. However, their decode step is slower for two reasons: (1) they evict every 128 steps, whereas \method\ compresses once per 1,024-token chunk, and (2) each eviction processes the whole cache, whereas \method\ compresses only within the latest completed chunk each time.

\subsection{Ablation: non-uniform vs.\ uniform compression}
\label{sec:ablation}

\method's compression is non-uniform in two respects, matching the two kinds of concentration in Figure~\ref{fig:concentration}: across tokens, since important tokens remain individual anchors while the rest are merged, and across heads, since each head receives its own budget. We separate the two on Qwen3.5-4B with two variants, each trained through both stages with \method's data, steps and settings at each ratio: (1) \textbf{uniform-budget \method\ (u\method)}, with every head at the average share, and (2) \textbf{CSA-style merging (CSA)}, in which no head keeps anchors and every $B = \alpha$ tokens of a chunk are merged into one summary token, so every head keeps exactly $1/\alpha$ of each chunk. The learned weights and position bias of this variant resemble the original CSA, but it has no sparse indexer or cross-layer cache reuse, so it is not a full reproduction of DeepSeek's CSA or CSA2.

\begin{table}[!ht]
\centering
\small
\setlength{\tabcolsep}{4pt}
\caption{\textbf{Non-uniform vs.\ uniform KV compression} on Qwen3.5-4B. Best variant per ratio in \textbf{bold}.}
\label{tab:ablation}
\begin{tabular}{llrrrrrrr}
\toprule
Compression ratio & Variant & RULER & HELMET & LongBench & AIME & MATH-500 & LCB & Avg. \\
\midrule
\multirow{3}{*}{4$\times$} & \method & \textbf{95.35} & 50.06 & 51.34 & \textbf{67.92} & \textbf{93.85} & 50.50 & \textbf{68.17} \\
 & u\method & 92.31 & 48.52 & 51.79 & 64.79 & 93.75 & \textbf{51.54} & 67.12 \\
 & CSA & 89.00 & \textbf{50.54} & \textbf{51.96} & 65.62 & 93.15 & 50.88 & 66.86 \\
\midrule
\multirow{3}{*}{8$\times$} & \method & \textbf{91.05} & \textbf{45.86} & \textbf{50.60} & 62.29 & \textbf{93.15} & \textbf{48.02} & \textbf{65.16} \\
 & u\method & 85.81 & 42.13 & 50.10 & \textbf{62.71} & 92.75 & 46.64 & 63.36 \\
 & CSA & 82.01 & 44.56 & 50.32 & 59.38 & 90.55 & 44.60 & 61.90 \\
\midrule
\multirow{3}{*}{16$\times$} & \method & \textbf{81.48} & 39.08 & \textbf{49.84} & \textbf{58.54} & \textbf{92.80} & \textbf{43.83} & \textbf{60.93} \\
 & u\method & 78.60 & 36.30 & 49.83 & 55.00 & 89.00 & 42.46 & 58.53 \\
 & CSA & 77.02 & \textbf{40.22} & 49.40 & 50.62 & 88.30 & 38.22 & 57.30 \\
\bottomrule
\end{tabular}
\end{table}

In Table~\ref{tab:ablation}, \method\ scores higher than CSA on RULER and AIME at every ratio, and its lead on long reasoning grows with the ratio, while HELMET and LongBench stay within about one point. With anchors chosen in the same way, giving every head the same budget (u\method) lowers RULER by 2.9--5.2 points and HELMET by 1.5--3.7 points across the three ratios, while LongBench stays within 0.5 points. On long reasoning, the uniform budget shows no clear gap at 4$\times$ and 8$\times$ compression but loses 1.4--3.8 points on every benchmark at 16$\times$ compression. Anchors with a uniform budget do not beat merging everywhere. u\method\ outperforms CSA on RULER at every ratio but is 2.0--3.9 points lower on HELMET. This is likely because RULER asks for verbatim retrieval of a few tokens, which anchors keep individually. HELMET's tasks instead draw on information spread over the whole context, which CSA's summary tokens record more finely, as each covers only $\alpha$ tokens instead of a 32-token block. Per-head budgets recover the loss on HELMET, and with both parts \method\ is close to or ahead of CSA on every benchmark and ratio. In addition, recent work~\citep{zhu2026periodic} shows that fixed-stride compression such as CSA exposes periodic weak spots in long-context retrieval with highly dense information. On a corresponding retrieval probe, \method\ shows much weaker four-token phase dependence than CSA, possibly due to its content-based anchor selection. More details can be found in Appendix~\ref{app:periodic}.

%% file: sections/related_work.tex
\section{Related Work}
\label{sec:related}

\paragraph{Existing KV cache compression.}
Prompt compression methods select which prompt tokens to retain after prefill. SnapKV~\citep{li2024snapkv} scores tokens by the attention they receive from the end of the prompt, and PyramidKV~\citep{cai2024pyramidkv} and Ada-KV~\citep{feng2024adakv} split its budget differently across layers and heads. KVzip~\citep{kim2025kvzip} scores tokens with a pass in which the model repeats the context, while FastKVzip~\citep{kim2026fastkvzip} and KVzap~\citep{jegou2026kvzap} use small trained scorers. Attention Matching~\citep{zweiger2026attentionmatching} instead constructs a small new cache whose attention outputs match those of the original. Decode compression methods bound the cache during generation. H2O~\citep{zhang2023h2o} and R-KV~\citep{cai2025rkv} rank tokens by attention, StreamingLLM~\citep{xiao2024streamingllm} by position and TriAttention~\citep{mao2026triattention} by frequency-domain statistics, whereas Random Attention~\citep{wang2026randomattention} evicts generated tokens at random while keeping all prompt tokens. DuoAttention~\citep{xiao2025duoattention}, RazorAttention~\citep{tang2024razorattention} and HeadKV~\citep{fu2025headkv} assign different budgets to different heads. \method\ differs from these methods in three respects. First, the model is fine-tuned on the compressed KV cache, whereas these methods do not adapt the model to it. Second, \method\ compresses prompt and generated tokens by the same rule in training, prefill and decode. Finally, it keeps the important tokens individually and merges the remaining tokens into block summaries rather than discarding them.

\paragraph{Trained compressed and sparse attention.}
DeepSeek-V4's CSA and Heavily Compressed Attention (HCA)~\citep{deepseekai2026deepseekv4} combine learned KV merging with a recent-token window, and DeepSeek-V4.1's CSA2~\citep{deepseekai2026deepseekv41} refines them. They are adopted during pretraining and merge every token at the same rate. \method\ instead converts existing models and keeps a non-uniform cache of individual anchors and merged block summaries under sensitivity-based per-head budgets. Sparse attention methods~\citep{yuan2025nsa,lu2025moba,zhao2025infllmv2,deepseekai2025deepseekv32,tang2024quest,ribar2024sparq}, on the other hand, let each query read only part of the cache while still storing the full cache, so the memory usage of the KV cache remains the same as in full attention. RocketKV~\citep{behnam2025rocketkv} combines KV compression and sparse attention as consecutive stages during prefill and decode, respectively. Finally, KV offloading~\citep{sun2025shadowkv,huang2025nosa,fu2026sparda} moves unselected entries to CPU memory at the cost of PCIe transfers during decode. \method\ instead shrinks the stored cache itself, and the two can be combined.

\paragraph{Learned compression for pretrained models.}
Locret~\citep{huang2024locret} trains additional heads that score which cache entries to evict. Dynamic Memory Compression (DMC)~\citep{nawrot2024dmc} teaches an existing model either to append each new token to the cache or to merge it into the last entry. Dynamic Memory Sparsification (DMS)~\citep{lancucki2025dms} learns per-token eviction decisions for each head and delays them by a short window, allowing information to pass to later tokens before eviction. DMC and DMS both decide token merging or eviction at runtime, so the exact KV compression ratio is not known in advance. \method\ instead selects anchors within each chunk under fixed per-head budgets and explicitly merges the remaining tokens into block summaries, so its nominal compression budget is fixed in advance; the realized ratio also depends on empty summary blocks and the uncompressed sinks and recent window. Activation Beacon~\citep{zhang2025beacon}, Landmark Attention~\citep{mohtashami2023landmark} and gist tokens~\citep{mu2023gist} learn short summaries of past context. Latent Context Language Models~\citep{li2026lclm} add a separate encoder, trained jointly with an existing model, that merges every block of tokens into one latent embedding. \method\ instead compresses the KV cache inside the model's own attention layers, without an encoder, and keeps the important tokens of each chunk as individual entries.

%% file: sections/conclusion.tex
\section{Conclusion}
\label{sec:conclusion}

We present \methodfull\ (\method), which enables an existing model, through short fine-tuning, to attend over a KV cache compressed by the same rule in training, prefill and decode. The cache is non-uniform: important tokens stay as individual anchors, the rest are merged into block summaries, and each attention head receives its own budget. On a full-attention model and two hybrid-attention models, \method\ achieves average scores comparable to the uncompressed model at 4--8$\times$ compression. At the same compression ratio, it substantially outperforms existing KV compression methods in most settings. It also outperforms a DeepSeek CSA-style uniform merging variant trained with the same recipe. On Qwen3.5-4B at 4$\times$ compression, measured prefill and decode timings yield up to 3.5$\times$ the estimated throughput of the uncompressed model under static batching. We hope \method\ encourages further research on trainable KV compression methods.

%% file: sections/appendix.tex
\makeatletter
\setlength{\@fptop}{0pt}
\setlength{\@fpsep}{20pt}
\setlength{\@fpbot}{0pt plus 1fil}
\makeatother

\section{Algorithms}
\label{app:algorithms}

Algorithms~\ref{alg:prefill} and~\ref{alg:decode} present one prefill step and one decode step of an \method\ layer. Training applies the same selection, summary and visibility rules as prefill. Both algorithms are written for one attention head, with its index $h$ omitted.

\SetKwComment{Cmt}{\#~}{}
\newcommand{\algcmtsty}[1]{\textcolor{gray}{\textit{#1}}}
\SetCommentSty{algcmtsty}
\begin{algorithm}[H]
\caption{\method\ prefill step of one attention layer.}
\label{alg:prefill}
\KwIn{layer inputs $x_i$ with the head's queries, keys and values $q_i, k_i, v_i = P_Q x_i, P_K x_i, P_V x_i$; anchor and merge LoRAs $\Delta^{\mathrm{a}}, \Delta^{\mathrm{m}}$; anchors per chunk $a_h$; sink tokens $\mathcal{S}$, the first $n_s$ tokens of the sequence; chunk size $C$, block size $B$, window size $W$}
\KwOut{the head's output $o_t$ at every position $t$}
\Cmt{score every token with the head's scorer}
$z_i \leftarrow \mathrm{MLP}(x_i)$\;
\For{each chunk $c$ followed by a later token}{
  \Cmt{keep up to $a_h$ anchors with the anchor LoRA; sink tokens do not compete}
  $\mathcal{A}_c \leftarrow \operatorname{argtopk}_{i \in c \setminus \mathcal{S}}(z_i,\, \min(a_h, |c\setminus\mathcal{S}|))$\; \nllabel{alg:prefill:first}
  $k^{\mathrm{a}}_i,\ v^{\mathrm{a}}_i \leftarrow (P_K + \Delta^{\mathrm{a}}_K)\, x_i,\ (P_V + \Delta^{\mathrm{a}}_V)\, x_i$ \ for $i \in \mathcal{A}_c$\;
  \For{each block $j$ of chunk $c$}{
    $\mathcal{R}_j \leftarrow j\setminus(\mathcal{A}_c\cup\mathcal{S})$\;
    \If{$\mathcal{R}_j \ne \varnothing$}{
      \Cmt{merge the remaining tokens with the merge LoRA}
      $k^{\mathrm{m}}_i,\ v^{\mathrm{m}}_i \leftarrow (P_K + \Delta^{\mathrm{m}}_K)\, x_i,\ (P_V + \Delta^{\mathrm{m}}_V)\, x_i$ \ for $i \in \mathcal{R}_j$\;
      $w_i \leftarrow \operatorname{softmax}_{i \in \mathcal{R}_j}(g\, z_i + \pi_i)$\;
      $k_\sigma,\ v_\sigma \leftarrow \sum_{i \in \mathcal{R}_j} w_i\, k^{\mathrm{m}}_i,\ \sum_{i \in \mathcal{R}_j} w_i\, v^{\mathrm{m}}_i$\;
      \Cmt{bias that lets the summary token stand in for $|\mathcal{R}_j|$ tokens}
      $\beta_\sigma \leftarrow \ln |\mathcal{R}_j| + b_\sigma$\; \nllabel{alg:prefill:last}
    }
  }
}
\For{each position $t$}{
  \Cmt{$\mathcal{E}_t$: anchors whose token, and summary tokens whose whole block, has left the recent window $[t{-}W, t]$}
  \Cmt{sinks are part of $\mathcal{E}_t$ like anchors, with their original keys and values $k_i, v_i$}
  \Cmt{$\mathcal{W}_t$: the uncompressed keys and values inside the window, with zero bias}
  $K_t,\ V_t,\ \beta_t \leftarrow \operatorname{stack}(\mathcal{E}_t \cup \mathcal{W}_t)$\;
  \Cmt{one softmax over both parts}
  $o_t \leftarrow \operatorname{softmax}\big( q_t K_t^\top / \sqrt{d} + \beta_t \big)\, V_t$\;
}
\end{algorithm}

\begin{algorithm}[H]
\caption{\method\ decode step of one attention layer.}
\label{alg:decode}
\KwIn{layer input $x_t$ of the new token with $q_t, k_t, v_t$; the head's cache: compressed entries $\mathcal{E}$ (sinks, anchors, summary tokens), recent window $\mathcal{W}$, and open chunk $\mathcal{O}$, not yet compressed; compression settings of Algorithm~\ref{alg:prefill}}
\KwOut{the head's output $o_t$}
\Cmt{add the new token, and keep only the last $W{+}1$ tokens in the window}
$\mathcal{O} \leftarrow \mathcal{O} \cup \{x_t\}$, \ $\mathcal{W} \leftarrow \{ (k_i, v_i, 0) : t{-}W \le i \le t \}$\;
\Cmt{read the compressed entries beyond the window, $\mathcal{E}_t \subseteq \mathcal{E}$, and the window in one softmax}
$K_t,\ V_t,\ \beta_t \leftarrow \operatorname{stack}(\mathcal{E}_t \cup \mathcal{W})$\;
$o_t \leftarrow \operatorname{softmax}\big( q_t K_t^\top / \sqrt{d} + \beta_t \big)\, V_t$\;
\If{$|\mathcal{O}| = C{+}1$}{
  $z_i \leftarrow \mathrm{MLP}(x_i)$ for the first $C$ tokens of $\mathcal{O}$\;
  \Cmt{the chunk is complete: compress its first $C$ tokens by lines~\ref{alg:prefill:first}--\ref{alg:prefill:last} of Algorithm~\ref{alg:prefill}}
  $\mathcal{E} \leftarrow \mathcal{E} \cup \{ (k^{\mathrm{a}}_i, v^{\mathrm{a}}_i, 0) \} \cup \{ (k_\sigma, v_\sigma, \beta_\sigma) \}$\;
  \Cmt{the first chunk also adds its sinks $(k_i, v_i, 0)$ for $i \in \mathcal{S}$}
  \Cmt{the last token opens the next chunk}
  $\mathcal{O} \leftarrow \{x_t\}$\;
}
\end{algorithm}

\paragraph{Key normalization and position encoding.}
The algorithms leave out two steps that depend on the model. Query--key normalization (QK-Norm) and RoPE are independent, and \method\ applies each of them only where the model does. With QK-Norm, the LoRA correction is added to a key before it is normalized, and a merged key is normalized after merging. With RoPE, the key of an anchor is rotated by the anchor's own position, whereas a merged key is rotated by the first position of its block. Qwen3-4B-Instruct-2507 and Qwen3.5-4B use both in their attention layers, and Nemotron-3-Nano-4B uses neither.

\section{Budget Calibration}
\label{app:calibration}

The per-head budgets are determined without training, on the original model.

\paragraph{Budget.}
For budgeting, we reserve $a_h$ anchors and up to $C/B$ summary tokens per compressed chunk for head $h$. We set this nominal average to $C/\alpha$ entries per chunk, which fixes the mean share $\bar{s}$, with $\bar{a}$ the mean anchor budget over heads:
\begin{equation}
\bar{a} + \frac{C}{B} = \frac{C}{\alpha}
\quad\Longleftrightarrow\quad
\bar{s} = 1 - \frac{\alpha}{B}.
\label{eq:budget}
\end{equation}
Blocks with no remaining non-anchor, non-sink tokens need no summary; a head that keeps the whole chunk needs none. The valid compressed entries can therefore occupy less than the nominal budget. The sinks and the recent window add uncompressed entries outside this budget, so the realized cache compression ratio need not equal $\alpha$.

\paragraph{Data and targets.}
We use the first 6 articles of 3K--13K tokens from the QuALITY v1.0.1 development set~\citep{pang2022quality}, with up to 20 questions each. The prompt consists of the article, the question and its options, formatted with the model's chat template with thinking off, or as raw text ending in ``Answer:'' for Qwen3-4B-Instruct-2507. The target is the original model's greedy answer to each question.

\begin{figure}[!htb]
\centering
\includegraphics[width=\textwidth]{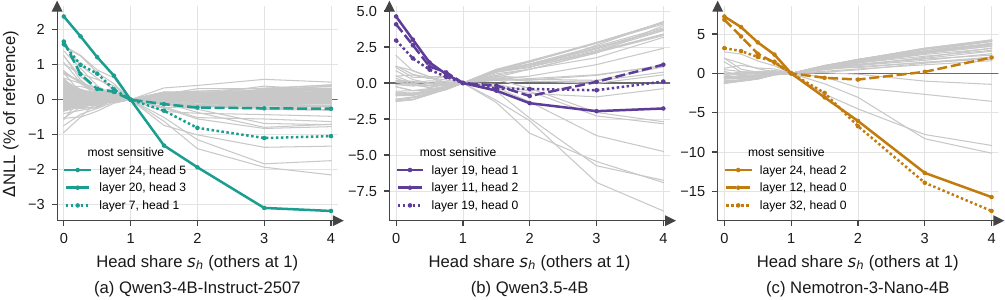}
\caption{\textbf{Calibration curves at 4$\times$ compression.} Change in answer NLL, normalized by the NLL of the compressed reference with all shares set to 1, as one head's share $s_h$ varies. Each gray line corresponds to one head. A head's sensitivity is its cost at share 0, namely the increase in NLL when its share drops from 1 to 0, and the three most sensitive heads are highlighted, with layers numbered as in the model.}
\label{fig:curves}
\end{figure}

\paragraph{Sensitivity curves.}
The article tokens are ranked by their KVzip+ scores. KVzip+~\citep{jegou2026kvzap} is a variant of KVzip~\citep{kim2025kvzip} that also scales each attention weight by the value's output contribution $\lVert P_O v\rVert$, divided by the query hidden-state norm. The candidate shares are 0, 0.25, 0.5, 0.75, 1, 1.5, 2, 3, 4, 6, 8, 12 and 16, up to $\alpha$ (0--4 at 4$\times$ compression). For every attention head and candidate share, we measure the target NLL while varying that head's share and holding the other shares at 1. Before selecting anchors, the proxy rescales all quotas by the inverse mean share to keep the total anchor budget fixed. Thus, other heads retain their shares but their token quotas also change. Costs are measured relative to the reference with all shares set to 1. We define a head's sensitivity as its cost at share 0, namely the increase in NLL when its share drops from 1 to 0. The probe is approximate: the prompt is prefilled without compression, and compression is applied only when scoring the answer, with anchors ranked across the article and untrained summaries for the remaining tokens. In the calibration curves of Figure~\ref{fig:curves} at 4$\times$ compression, the few sensitive heads lose the most when their share drops below 1 and gain when it rises above it, whereas most heads are flat.

\begin{figure}[!htb]
\centering
\includegraphics[width=\textwidth]{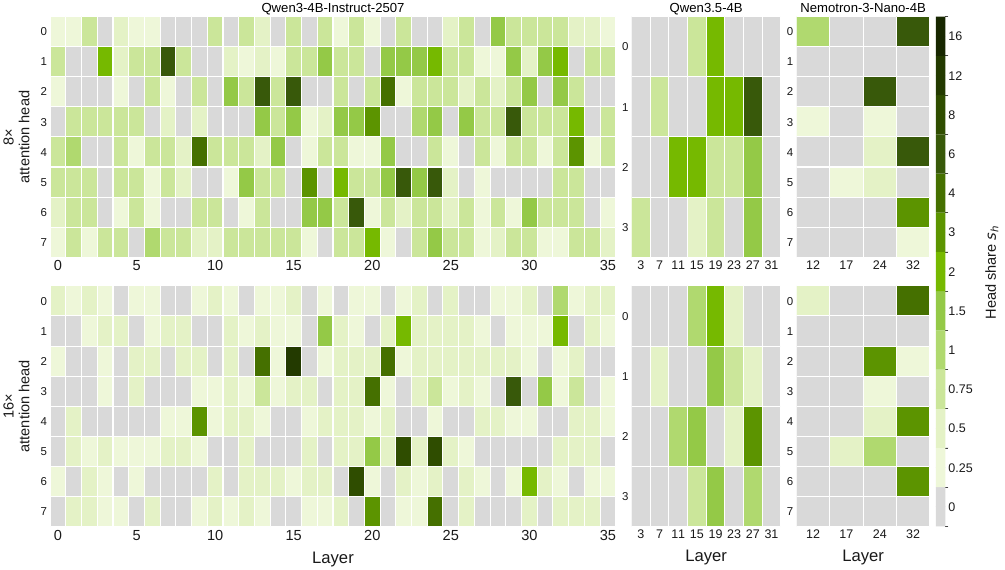}
\caption{\textbf{Per-head budgets at 8$\times$ (top) and 16$\times$ (bottom) compression ratios}, as used in training, on the candidate shares up to $\alpha$. As the budget shrinks, more heads drop to share 0 and the remaining budget concentrates in fewer heads.}
\label{fig:layouts_ratio}
\end{figure}

\paragraph{Search.}
The swap search of Attention Matching~\citep{zweiger2026attentionmatching} minimizes the sum of these per-head cost estimates under the mean-share constraint of Equation~\eqref{eq:budget}, and the result is rounded to the candidate shares with the mean restored. The budgets at 8$\times$ and 16$\times$ compression are solved in the same way at their own $\alpha$. The solver exploits the trade-off between sensitive and flat heads at every ratio, as Figure~\ref{fig:layouts} shows for 4$\times$ compression and Figure~\ref{fig:layouts_ratio} for 8$\times$ and 16$\times$ compression.

\section{Training Details}
\label{app:training}

\paragraph{Configuration.}
We use a single configuration, shared by all models and ratios: chunk size and window size $C{=}W{=}1{,}024$, block size $B{=}32$, $n_s{=}4$ sink tokens, LoRA rank $r{=}16$, and an fp32 scorer MLP with 512 hidden units. Each model is trained separately at $\alpha{=}4$, 8 and 16, with nominal average budgets of 224, 96 and 32 anchors per chunk, respectively, plus up to 32 summary tokens. The two stages together process about 4.2B tokens, and we report the final checkpoint of every run without checkpoint selection.

\paragraph{Hyperparameters.}
The three models share the settings of both stages, which are listed in Table~\ref{tab:training}. We optimize with AdamW ($\beta_1{=}0.9$, $\beta_2{=}0.95$, $\epsilon{=}10^{-8}$, weight decay 0.01) using fp32 master weights, gradient clipping at norm 1.0, a 50-step learning-rate warm-up and cosine decay to $10^{-6}$. The scorer loss of Equation~\eqref{eq:scorer} in the warm-up stage is computed per sample and attention head over all tokens $i$, with $\tau{=}2$ and weight 1. In compressed training, the loss of each sequence in Equation~\eqref{eq:sft} is multiplied by a weight that depends on its data source, 0.3 for the synthetic tasks and 0.7 for the other sources, and is averaged over the sequences of a step.

\begin{table}[!htb]
\centering
\small
\caption{Training configuration.}
\label{tab:training}
\begin{tabularx}{\textwidth}{lXX}
\toprule
 & Warm-up & Compressed training \\
\midrule
Trains & \method\ parameters & all parameters \\
Context $\times$ sequences per step & 16K $\times$ 128 & 64K $\times$ 32 \\
Steps & 1,000 & 1,000 \\
Learning rate & $10^{-3}$ & $10^{-5}$ \\
Schedule & 50-step warm-up, cosine & same \\
Data & pretraining text & general conversations, long-document question answering, synthetic long-context tasks, and reasoning traces for the reasoning models \\
Loss & $\mathcal{L}_{\mathrm{KD}}$ at every position, plus $\mathcal{L}_{\mathrm{S}}$ with $\tau{=}2$ & $\mathcal{L}_{\mathrm{KD}}$ plus $\mathcal{L}_{\mathrm{CE}}$ on the assistant's response tokens \\
\bottomrule
\end{tabularx}
\end{table}

\paragraph{Training cost.}
Each stage runs on 32 H100 GPUs, and every step processes 2.1M tokens. Training both stages at 4$\times$ compression takes 437 GPU-hours on Qwen3-4B-Instruct-2507, 299 on Qwen3.5-4B and 160 on Nemotron-3-Nano-4B, 896 in total, and \method\ adds 0.2--1.4\% parameters to each model. Attention Matching moves the cost to inference instead. With its QA recipe, compressing the HELMET prompts of the three models takes about 2,600 GPU-hours, nearly three times the cost of training \method\ on all three at 4$\times$ compression.

\section{Evaluation Details}
\label{app:eval}

\paragraph{Long context.}
RULER uses its official generator at 64K tokens with each model's tokenizer. HELMET uses its official 64K configurations, 7 categories and 21 datasets with 100 samples per dataset, or 500 for in-context learning, and we report the official average over its seven categories. We use GPT-5.2 to judge the HELMET tasks that were originally designed for a GPT-4o judge. For LongBench, we use 14 tasks and truncate prompts longer than 64K tokens in the middle. Decoding is greedy with thinking off for all three benchmarks.

\paragraph{Long reasoning.}
For Qwen3.5-4B and Nemotron-3-Nano-4B, we enable thinking and allow up to 64K output tokens. We use 8 seeds per problem for AIME 2024 and 2025, and 4 seeds for MATH-500 and LiveCodeBench v6. Each model uses its own math prompt, a standard boxed-answer prompt for Qwen3.5-4B and NeMo-Skills' prompt for Nemotron-3-Nano-4B. Sampling follows each model card: temperature 1.0, top-$p$ 0.95, top-$k$ 20 and presence penalty 1.5 for Qwen3.5-4B, and temperature 1.0 and top-$p$ 0.95 for Nemotron-3-Nano-4B. Answers are extracted from the text after the last \texttt{</think>} if it contains a boxed answer, and from the whole generation otherwise. LiveCodeBench uses its official prompt, code extraction and tests. We report the mean and the standard error over seeds in Table~\ref{tab:longgen_full}.

\paragraph{Throughput estimation.}
\label{app:throughput}
We estimate request throughput under static batching for requests with $L$ prompt tokens and $L$ generated tokens. For a batch of $b$ requests, the estimated duration is $b\,t_{\mathrm{prefill}} + T_{\mathrm{decode}}(b,L)$, giving $3600b/(b\,t_{\mathrm{prefill}} + T_{\mathrm{decode}}(b,L))$ requests per hour when times are in seconds. Here $t_{\mathrm{prefill}}$ is the measured time to first token per request at batch 4, applied to each request in the batch. We estimate $T_{\mathrm{decode}}$ by trapezoidal integration of the measured step times at $L/8$, $L/4$, $L/2$, $3L/4$ and $L$ generated tokens, with linear extrapolation back to zero. This assumes sequential prefill followed by batched decode, with no overlap between phases. Figure~\ref{fig:e2e} reports batch 4 and the largest tested batch that fits in memory for each method and length. The latter is found with a batch-size ladder and is not necessarily the exact maximum. These are estimates from component timings, not direct measurements of a serving scheduler.

\section{Baseline Settings}
\label{app:baselines}

Every baseline runs its official implementation, or its implementation in kvpress~\citep{devoto2025expectedattention} for SnapKV and KVzip, through an adapter, on our models, harness, prompts, sampling and seeds. On the hybrid-attention models, every method acts only on the attention layers and leaves the Mamba2 and Gated DeltaNet states untouched.

\paragraph{Budgets.}
To ensure a fair comparison, every baseline keeps the newest tokens uncompressed, as \method\ does with its recent window, and uses a nominal budget of $1/\alpha$ of the older tokens for its compressed entries. Prompt compression methods apply this rule once after prefill, with the newest 1,024 prompt tokens in place of their own recency windows. Decode compression methods apply it at every eviction, with a recent window of at most 1,024 tokens: Random Attention evicts every 64 steps, and R-KV, TriAttention and FastKVzip every 128 steps. This matches the nominal budget for the portion of the cache being compressed at each compression event, rather than the total cache size at every decode step. Prompt-only methods retain all subsequently generated tokens. Random Attention and TriAttention keep the prompt intact, as their official implementations do, whereas R-KV and FastKVzip, like \method, compress the whole cache, including the prompt. Keeping the prompt intact favors Random Attention and TriAttention in the reasoning comparison.

\paragraph{Question handling.}
SnapKV, KVzip and Attention Matching compress the context without the question, which is then fed on the compressed cache. This setting follows the cache-reuse motivation and evaluation protocol of KVzip. KVzip shows that a KV cache compressed by SnapKV for the first question loses accuracy when reused for different questions, so withholding the question evaluates compression without access to future queries. \method\ likewise compresses each chunk before the question arrives. FastKVzip prefills the question with the context, but its scores are causal and do not depend on the question.

\paragraph{Settings.}
Scoring and eviction settings follow the official implementations, under the same compression ratios and with the question handling described above. FastKVzip uses its released or trained gates, which are small scorers trained with the model frozen. Random Attention evicts at random, independently for each attention head. TriAttention uses its official experiment settings with per-model calibration statistics. R-KV scores tokens with the attention of the last 8 queries, mixed with key redundancy at weight 0.1. Attention Matching uses AM-HighestAttnKeys with on-policy reference queries, non-negative least-squares (NNLS) score biases and least-squares values, with the authors' \texttt{repeat} queries for RULER and \texttt{ss-plus-repeat} queries for HELMET and LongBench, and compacts the cache in 10,000-token chunks. Its per-head budgets are the released ones for Qwen3-4B-Instruct-2507 and, for the hybrid-attention models, those produced by the repository's own head-budget optimization, applied unchanged at every ratio.

\section{Additional Accuracy Analysis}
\label{app:pertask}

\paragraph{Long context.}
At 4$\times$ compression, \method\ matches or outperforms the uncompressed model in 6 of the 9 cases of Table~\ref{tab:longctx_full} and is within 1.8 points in the other three. On Qwen3-4B-Instruct-2507, KVzip is 0.7 points ahead of \method\ on HELMET, the one case where a baseline leads. On the hybrid-attention models, KVzip and FastKVzip fall 4.3--18.5 HELMET points below the uncompressed model. From 4$\times$ to 16$\times$, \method's RULER lead over the strongest baseline grows from 2.5 to 25.7 points on Qwen3-4B-Instruct-2507 and from 4.6 to 13.6 points on Nemotron-3-Nano-4B. On Qwen3-4B-Instruct-2507, \method\ stays within about 3 points of the uncompressed model on every benchmark at 8$\times$ compression, whereas on the hybrid-attention models it loses about 15 RULER points at 16$\times$ compression.

\begin{table}[!ht]
\centering
\small
\setlength{\tabcolsep}{4pt}
\caption{\textbf{Long context per benchmark}, with RULER, HELMET and LongBench at up to 64K (HELMET graded with GPT-5.2), the scores averaged in Figure~\ref{fig:main}a--c. Best compressed method in \textbf{bold}.}
\label{tab:longctx_full}
\begin{tabular}{llrcrrrrr}
\toprule
Model & Benchmark & Uncompressed & Ratio & \method & SnapKV & KVzip & FastKVzip & Attn.\ Matching \\
\midrule
\multirow{9}{*}{\shortstack[l]{Qwen3-4B-\\Instruct-2507}} & \multirow{3}{*}{RULER} & \multirow{3}{*}{91.21} & 4$\times$ & \textbf{93.69} & 38.16 & 90.60 & 91.16 & 89.70 \\
 &  &  & 8$\times$ & \textbf{93.84} & 32.55 & 83.23 & 82.34 & 87.16 \\
 &  &  & 16$\times$ & \textbf{90.45} & 25.63 & 64.78 & 59.81 & 63.00 \\
\cmidrule{2-9}
 & \multirow{3}{*}{HELMET} & \multirow{3}{*}{50.99} & 4$\times$ & 49.78 & 27.28 & \textbf{50.50} & 49.14 & 45.81 \\
 &  &  & 8$\times$ & \textbf{47.98} & 22.08 & 44.86 & 40.16 & 43.10 \\
 &  &  & 16$\times$ & \textbf{41.99} & 17.88 & 32.14 & 33.29 & 37.01 \\
\cmidrule{2-9}
 & \multirow{3}{*}{LongBench} & \multirow{3}{*}{47.52} & 4$\times$ & \textbf{50.75} & 41.02 & 47.97 & 48.03 & 47.05 \\
 &  &  & 8$\times$ & \textbf{50.10} & 36.65 & 45.56 & 44.76 & 45.65 \\
 &  &  & 16$\times$ & \textbf{49.06} & 32.57 & 35.62 & 37.14 & 42.59 \\
\midrule
\multirow{9}{*}{Qwen3.5-4B} & \multirow{3}{*}{RULER} & \multirow{3}{*}{96.31} & 4$\times$ & \textbf{95.35} & 47.32 & 86.67 & 85.45 & 78.68 \\
 &  &  & 8$\times$ & \textbf{91.05} & 39.87 & 48.37 & 42.26 & 54.41 \\
 &  &  & 16$\times$ & \textbf{81.48} & 35.37 & 29.25 & 28.00 & 37.48 \\
\cmidrule{2-9}
 & \multirow{3}{*}{HELMET} & \multirow{3}{*}{51.83} & 4$\times$ & \textbf{50.06} & 26.18 & 33.34 & 33.94 & 36.94 \\
 &  &  & 8$\times$ & \textbf{45.86} & 20.89 & 16.54 & 20.29 & 30.46 \\
 &  &  & 16$\times$ & \textbf{39.08} & 16.72 & 8.96 & 12.93 & 26.33 \\
\cmidrule{2-9}
 & \multirow{3}{*}{LongBench} & \multirow{3}{*}{46.52} & 4$\times$ & \textbf{51.34} & 37.65 & 37.76 & 38.71 & 39.15 \\
 &  &  & 8$\times$ & \textbf{50.60} & 32.70 & 26.84 & 32.27 & 35.66 \\
 &  &  & 16$\times$ & \textbf{49.84} & 28.94 & 22.91 & 29.42 & 31.49 \\
\midrule
\multirow{9}{*}{\shortstack[l]{Nemotron-3-\\Nano-4B}} & \multirow{3}{*}{RULER} & \multirow{3}{*}{92.83} & 4$\times$ & \textbf{93.18} & 36.08 & 87.92 & 88.55 & 75.15 \\
 &  &  & 8$\times$ & \textbf{89.49} & 33.00 & 74.71 & 70.49 & 69.26 \\
 &  &  & 16$\times$ & \textbf{77.64} & 31.75 & 51.85 & 36.78 & 64.00 \\
\cmidrule{2-9}
 & \multirow{3}{*}{HELMET} & \multirow{3}{*}{34.85} & 4$\times$ & \textbf{41.58} & 16.05 & 30.55 & 29.15 & 24.16 \\
 &  &  & 8$\times$ & \textbf{37.67} & 12.62 & 22.68 & 21.44 & 20.16 \\
 &  &  & 16$\times$ & \textbf{28.78} & 11.01 & 13.22 & 13.34 & 18.39 \\
\cmidrule{2-9}
 & \multirow{3}{*}{LongBench} & \multirow{3}{*}{44.36} & 4$\times$ & \textbf{47.59} & 36.55 & 37.00 & 38.19 & 37.07 \\
 &  &  & 8$\times$ & \textbf{45.32} & 32.48 & 31.28 & 33.22 & 33.88 \\
 &  &  & 16$\times$ & \textbf{40.80} & 29.35 & 27.50 & 29.26 & 32.10 \\
\bottomrule
\end{tabular}
\end{table}

\begin{figure}[!ht]
\centering
\begin{minipage}[c]{0.455\textwidth}
  \centering
  \includegraphics[width=\linewidth]{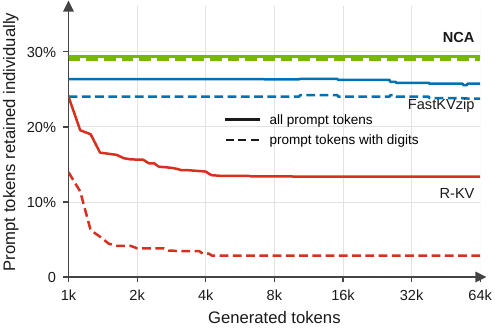}
\end{minipage}\hfill
\begin{minipage}[c]{0.50\textwidth}
\caption{\textbf{Re-ranking the whole cache discards the prompt.} Share of prompt tokens kept as individual entries during generation, for all prompt tokens (solid) and for those containing digits, which hold the problem's numbers (dashed), on Qwen3.5-4B AIME (16 problems) at 4$\times$ compression.}
\label{fig:retention}
\end{minipage}
\end{figure}

\paragraph{Long reasoning.}
At 8$\times$ and 16$\times$ compression, Table~\ref{tab:longgen_full} shows that \method\ stays above the uncompressed model on AIME and MATH-500 on Qwen3.5-4B, whereas Random Attention and TriAttention lose 14--29 AIME points. Its LiveCodeBench score does fall from 50.5 to 43.8 between 4$\times$ and 16$\times$ compression. On Qwen3.5-4B, R-KV fails because it evicts the problem statement. As Figure~\ref{fig:retention} shows, it re-ranks the whole cache every 128 steps and, within 2K generated tokens, keeps almost none of the prompt's digit tokens. These tokens hold the problem's numbers, which the solution needs and the rest of the prompt cannot supply. As a result, 64\% of its answers later restate a truncated or different problem, and only 3.1\% finish within the output limit. Keeping the whole prompt raises its AIME score to 38.3, still below Random Attention and TriAttention. FastKVzip keeps about a quarter of the prompt throughout, close to its overall budget. \method\ keeps 29\% of the prompt as anchors and merges the rest into summary tokens. This exceeds its average anchor share of a chunk, which implies that its scorer favors the prompt over the generated tokens that share its chunk.

\begin{table}[!ht]
\centering
\small
\setlength{\tabcolsep}{3pt}
\caption{\textbf{Long reasoning per benchmark}, the scores averaged in Figure~\ref{fig:main}d--e: mean $\pm$ standard error over 8 seeds for AIME (the 2024 and 2025 problems) and 4 seeds for MATH-500 and LiveCodeBench (LCB). Best compressed method in \textbf{bold}.}
\label{tab:longgen_full}
\begin{tabular}{lcrrrrrr}
\toprule
Benchmark & Ratio & Uncompressed & \method & Random & TriAttention & R-KV & FastKVzip \\
\midrule
\multicolumn{8}{l}{\textit{Qwen3.5-4B}} \\
\multirow{3}{*}{AIME} & 4$\times$ & \multirow{3}{*}{56.04{\scriptsize\,$\pm$\,1.44}} & \textbf{67.92{\scriptsize\,$\pm$\,1.83}} & 48.75{\scriptsize\,$\pm$\,1.21} & 46.67{\scriptsize\,$\pm$\,1.04} & 0.83{\scriptsize\,$\pm$\,0.31} & 19.38{\scriptsize\,$\pm$\,1.41} \\
 & 8$\times$ &  & \textbf{62.29{\scriptsize\,$\pm$\,1.18}} & 41.67{\scriptsize\,$\pm$\,0.94} & 39.38{\scriptsize\,$\pm$\,1.26} & 0.00{\scriptsize\,$\pm$\,0.00} & 2.50{\scriptsize\,$\pm$\,0.45} \\
 & 16$\times$ &  & \textbf{58.54{\scriptsize\,$\pm$\,1.90}} & 33.96{\scriptsize\,$\pm$\,0.54} & 27.50{\scriptsize\,$\pm$\,1.18} & 0.00{\scriptsize\,$\pm$\,0.00} & 0.00{\scriptsize\,$\pm$\,0.00} \\
\cmidrule{1-8}
\multirow{3}{*}{MATH-500} & 4$\times$ & \multirow{3}{*}{90.20{\scriptsize\,$\pm$\,0.36}} & \textbf{93.85{\scriptsize\,$\pm$\,0.41}} & 90.35{\scriptsize\,$\pm$\,0.46} & 90.30{\scriptsize\,$\pm$\,0.10} & 32.80{\scriptsize\,$\pm$\,0.85} & 60.80{\scriptsize\,$\pm$\,1.33} \\
 & 8$\times$ &  & \textbf{93.15{\scriptsize\,$\pm$\,0.39}} & 87.15{\scriptsize\,$\pm$\,0.57} & 87.60{\scriptsize\,$\pm$\,0.29} & 19.75{\scriptsize\,$\pm$\,0.67} & 33.50{\scriptsize\,$\pm$\,0.10} \\
 & 16$\times$ &  & \textbf{92.80{\scriptsize\,$\pm$\,0.18}} & 84.85{\scriptsize\,$\pm$\,0.21} & 82.65{\scriptsize\,$\pm$\,0.15} & 16.95{\scriptsize\,$\pm$\,0.35} & 18.10{\scriptsize\,$\pm$\,0.56} \\
\cmidrule{1-8}
\multirow{3}{*}{LCB} & 4$\times$ & \multirow{3}{*}{49.23{\scriptsize\,$\pm$\,0.99}} & \textbf{50.50{\scriptsize\,$\pm$\,0.91}} & 44.93{\scriptsize\,$\pm$\,0.09} & 44.60{\scriptsize\,$\pm$\,0.21} & 10.46{\scriptsize\,$\pm$\,0.50} & 28.63{\scriptsize\,$\pm$\,0.73} \\
 & 8$\times$ &  & \textbf{48.02{\scriptsize\,$\pm$\,0.48}} & 39.37{\scriptsize\,$\pm$\,0.42} & 40.97{\scriptsize\,$\pm$\,0.39} & 4.63{\scriptsize\,$\pm$\,0.41} & 5.84{\scriptsize\,$\pm$\,0.33} \\
 & 16$\times$ &  & \textbf{43.83{\scriptsize\,$\pm$\,0.43}} & 35.13{\scriptsize\,$\pm$\,0.41} & 34.80{\scriptsize\,$\pm$\,0.50} & 2.59{\scriptsize\,$\pm$\,0.19} & 1.32{\scriptsize\,$\pm$\,0.31} \\
\midrule
\multicolumn{8}{l}{\textit{Nemotron-3-Nano-4B}} \\
\multirow{3}{*}{AIME} & 4$\times$ & \multirow{3}{*}{78.12{\scriptsize\,$\pm$\,1.74}} & \textbf{76.67{\scriptsize\,$\pm$\,0.83}} & 73.75{\scriptsize\,$\pm$\,0.88} & -- & 49.58{\scriptsize\,$\pm$\,1.08} & 61.25{\scriptsize\,$\pm$\,1.47} \\
 & 8$\times$ &  & \textbf{71.25{\scriptsize\,$\pm$\,1.80}} & 68.75{\scriptsize\,$\pm$\,0.76} & -- & 24.38{\scriptsize\,$\pm$\,1.81} & 25.21{\scriptsize\,$\pm$\,1.62} \\
 & 16$\times$ &  & \textbf{68.54{\scriptsize\,$\pm$\,0.73}} & 67.92{\scriptsize\,$\pm$\,0.93} & -- & 13.54{\scriptsize\,$\pm$\,1.49} & 8.33{\scriptsize\,$\pm$\,0.89} \\
\cmidrule{1-8}
\multirow{3}{*}{MATH-500} & 4$\times$ & \multirow{3}{*}{93.20{\scriptsize\,$\pm$\,0.38}} & 92.60{\scriptsize\,$\pm$\,0.42} & \textbf{92.70{\scriptsize\,$\pm$\,0.35}} & -- & 87.75{\scriptsize\,$\pm$\,0.38} & 90.45{\scriptsize\,$\pm$\,0.62} \\
 & 8$\times$ &  & 91.35{\scriptsize\,$\pm$\,0.38} & \textbf{92.10{\scriptsize\,$\pm$\,0.29}} & -- & 82.70{\scriptsize\,$\pm$\,0.93} & 82.80{\scriptsize\,$\pm$\,0.74} \\
 & 16$\times$ &  & 91.45{\scriptsize\,$\pm$\,0.41} & \textbf{91.60{\scriptsize\,$\pm$\,0.47}} & -- & 77.80{\scriptsize\,$\pm$\,0.61} & 74.20{\scriptsize\,$\pm$\,0.41} \\
\cmidrule{1-8}
\multirow{3}{*}{LCB} & 4$\times$ & \multirow{3}{*}{54.63{\scriptsize\,$\pm$\,0.32}} & \textbf{52.64{\scriptsize\,$\pm$\,1.12}} & 51.82{\scriptsize\,$\pm$\,0.85} & -- & 43.39{\scriptsize\,$\pm$\,0.59} & 43.61{\scriptsize\,$\pm$\,0.39} \\
 & 8$\times$ &  & 49.56{\scriptsize\,$\pm$\,0.71} & \textbf{50.39{\scriptsize\,$\pm$\,1.05}} & -- & 32.54{\scriptsize\,$\pm$\,0.06} & 28.58{\scriptsize\,$\pm$\,0.50} \\
 & 16$\times$ &  & 44.77{\scriptsize\,$\pm$\,0.74} & \textbf{46.48{\scriptsize\,$\pm$\,0.83}} & -- & 24.67{\scriptsize\,$\pm$\,0.40} & 19.77{\scriptsize\,$\pm$\,0.33} \\
\bottomrule
\end{tabular}
\vspace{8pt}  %
\end{table}

\section{Training Without Compression}
\label{sec:dense_control}

The main comparisons use the original models as the reference, since these are the models that the baselines compress. \method\ also fine-tunes the model, so Table~\ref{tab:dense_control} adds a control for each model that separates the effect of compression from that of training. The control is the original model fine-tuned with its full KV cache, using the same data mixture, loss, optimizer settings and 1,000 steps at 64K as \method's compressed-training stage, without the warm-up.

\begin{table}[!ht]
\centering
\small
\setlength{\tabcolsep}{5pt}
\caption{\textbf{Training without compression.} Original models, uncompressed controls fine-tuned with the data and settings of \method's compressed-training stage, and \method\ at 4$\times$ compression, evaluated as in Figure~\ref{fig:main}. Qwen3-4B-Instruct-2507 has no thinking mode and is not evaluated on long reasoning.}
\label{tab:dense_control}
\begin{tabular}{llrrrrrr}
\toprule
 & & \multicolumn{3}{c}{Long context} & \multicolumn{3}{c}{Long reasoning} \\
\cmidrule(lr){3-5}\cmidrule(lr){6-8}
Model & Variant & RULER & HELMET & LongBench & AIME & MATH-500 & LCB \\
\midrule
\multirow{3}{*}{\shortstack[l]{Qwen3-4B-\\Instruct-2507}} & Original & 91.21 & 50.99 & 47.52 & -- & -- & -- \\
 & Fine-tuned & 93.33 & 50.56 & 50.49 & -- & -- & -- \\
 & \method\ (4$\times$) & 93.69 & 49.78 & 50.75 & -- & -- & -- \\
\midrule
\multirow{3}{*}{Qwen3.5-4B} & Original & 96.31 & 51.83 & 46.52 & 56.04 & 90.20 & 49.23 \\
 & Fine-tuned & 96.00 & 54.10 & 52.41 & 71.25 & 95.50 & 56.00 \\
 & \method\ (4$\times$) & 95.35 & 50.06 & 51.34 & 67.92 & 93.85 & 50.50 \\
\midrule
\multirow{3}{*}{\shortstack[l]{Nemotron-3-\\Nano-4B}} & Original & 92.83 & 34.85 & 44.36 & 78.12 & 93.20 & 54.63 \\
 & Fine-tuned & 94.72 & 44.31 & 48.90 & 80.42 & 93.55 & 56.17 \\
 & \method\ (4$\times$) & 93.18 & 41.58 & 47.59 & 76.67 & 92.60 & 52.64 \\
\bottomrule
\end{tabular}
\end{table}

At nominal 4$\times$ compression, \method\ stays close to the fine-tuned control on the long-context benchmarks. It is within 0.8 points on every benchmark for Qwen3-4B-Instruct-2507 and about 2 points lower on average on the two hybrid-attention models, with most of this gap on HELMET. On long reasoning, the gap is slightly larger, about 3 points on average. The fine-tuned control also scores above the original model on LongBench for all three models and on long reasoning for Qwen3.5-4B, so the additional training contributes to \method's gains over the original models on these benchmarks. DeepSeek-V4 and DeepSeek-V4.1~\citep{deepseekai2026deepseekv4,deepseekai2026deepseekv41}, which are pretrained with compressed attention, indicate that a model can learn to use a compressed KV cache without a noticeable accuracy drop when given enough training. We therefore expect that longer fine-tuning with more reasoning SFT data, or a dedicated reinforcement learning phase for reasoning, could close the gap between \method\ and the fine-tuned control on long reasoning.

\section{Periodic Weak-Spot Probe}
\label{app:periodic}

\begin{figure}[!ht]
\centering
\begin{minipage}[c]{0.51\textwidth}
  \centering
  \includegraphics[width=\linewidth]{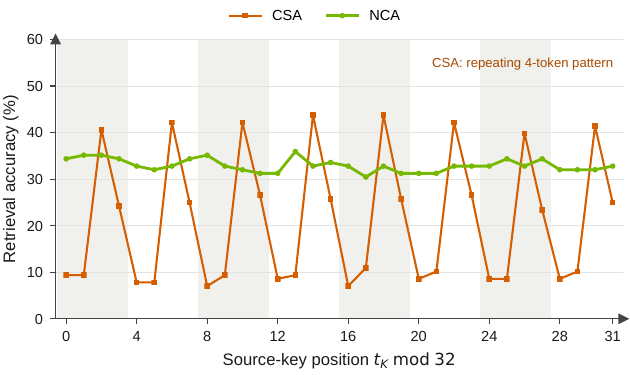}
\end{minipage}\hfill
\begin{minipage}[c]{0.445\textwidth}
\caption{\textbf{Periodic weak spots: \method\ vs.\ CSA} on Qwen3.5-4B at 4$\times$ compression. Retrieval accuracy by source-key position modulo 32. Alternating bands mark groups of four tokens, which is CSA's block size.}
\label{fig:periodic}
\end{minipage}
\end{figure}

Prior work~\citep{zhu2026periodic} shows that fixed-stride compression can make retrieval depend on the source token's position modulo the stride. We adapt its key--value retrieval probe to the \method\ and CSA checkpoints at 4$\times$ compression in Table~\ref{tab:ablation}. In Figure~\ref{fig:periodic}, CSA, whose block size is $B=4$, has a repeating four-token pattern, with accuracy ranging from 8.2\% to 42.0\% across the four phases. \method\ varies by only 0.3 points across these phases, and a permutation test detects no effect of its own 32-token block phase either. Averaged over the same prompts, \method\ scores 33.0\% vs.\ 21.2\% for CSA, although CSA is stronger at one of the four phases. On this probe, \method\ shows much weaker four-token phase dependence than CSA, possibly due to its content-based anchor selection.

\FloatBarrier
\section{Detailed Accuracy Results}
\label{app:detailed}

We present 11 detailed tables with the per-task accuracy results behind the previous sections. In the tables with several methods, the best compressed method at each ratio is in \textbf{bold}.

\input{tables/detail_all}

\input{tables/length_ruler}
\input{tables/length_helmet}

%% file: tables/detail_all.tex
\input{tables/detail_ruler_q2507}
\input{tables/detail_helmet_q2507}
\input{tables/detail_longbench_q2507}
\input{tables/detail_ruler_q35}
\input{tables/detail_helmet_q35}
\input{tables/detail_longbench_q35}
\input{tables/detail_ruler_n4b}
\input{tables/detail_helmet_n4b}
\input{tables/detail_longbench_n4b}

%% file: tables/detail_ruler_q2507.tex
\begin{table}[!htbp]
\centering
\scriptsize
\setlength{\tabcolsep}{3.6pt}
\caption{RULER at 64K per task, Qwen3-4B-Instruct-2507.}
\label{tab:detail_ruler_q2507}
\begin{tabular}{llrrrrrrrrrrrrrr}
\toprule
Ratio & Method & \multicolumn{1}{c}{\rlap{\rotatebox{55}{Single 1}}} & \multicolumn{1}{c}{\rlap{\rotatebox{55}{Single 2}}} & \multicolumn{1}{c}{\rlap{\rotatebox{55}{Single 3}}} & \multicolumn{1}{c}{\rlap{\rotatebox{55}{Multi-key 1}}} & \multicolumn{1}{c}{\rlap{\rotatebox{55}{Multi-key 2}}} & \multicolumn{1}{c}{\rlap{\rotatebox{55}{Multi-key 3}}} & \multicolumn{1}{c}{\rlap{\rotatebox{55}{Multi-value}}} & \multicolumn{1}{c}{\rlap{\rotatebox{55}{Multi-query}}} & \multicolumn{1}{c}{\rlap{\rotatebox{55}{Var.\ tracking}}} & \multicolumn{1}{c}{\rlap{\rotatebox{55}{Common words}}} & \multicolumn{1}{c}{\rlap{\rotatebox{55}{Frequent words}}} & \multicolumn{1}{c}{\rlap{\rotatebox{55}{QA 1}}} & \multicolumn{1}{c}{\rlap{\rotatebox{55}{QA 2}}} & \multicolumn{1}{c}{\rlap{\rotatebox{55}{Avg.}}} \\
\midrule
-- & Uncompressed & 100.0 & 100.0 & 100.0 & 100.0 & 98.0 & 96.0 & 100.0 & 99.5 & 98.4 & 67.2 & 98.7 & 60.0 & 68.0 & 91.2 \\
\midrule
\multirow{5}{*}{4$\times$} & \method & \textbf{100.0} & \textbf{100.0} & \textbf{100.0} & \textbf{100.0} & \textbf{100.0} & \textbf{100.0} & 99.0 & \textbf{99.5} & \textbf{100.0} & \textbf{96.2} & \textbf{99.3} & 66.0 & 58.0 & \textbf{93.7} \\
 & SnapKV & 94.0 & 76.0 & 2.0 & 22.0 & 6.0 & 2.0 & 12.0 & 17.5 & 96.8 & 35.8 & 94.0 & 14.0 & 24.0 & 38.2 \\
 & KVzip & \textbf{100.0} & \textbf{100.0} & \textbf{100.0} & 98.0 & 98.0 & 90.0 & \textbf{100.0} & 99.0 & 98.8 & 70.0 & 96.0 & 62.0 & 66.0 & 90.6 \\
 & FastKVzip & \textbf{100.0} & \textbf{100.0} & \textbf{100.0} & 98.0 & 96.0 & 94.0 & 96.5 & 99.0 & 99.2 & 70.4 & 96.0 & \textbf{68.0} & \textbf{68.0} & 91.2 \\
 & Attn.\ Matching & 98.0 & \textbf{100.0} & \textbf{100.0} & \textbf{100.0} & 98.0 & 96.0 & \textbf{100.0} & \textbf{99.5} & 95.6 & 65.0 & 94.0 & 56.0 & 64.0 & 89.7 \\
\midrule
\multirow{5}{*}{8$\times$} & \method & \textbf{100.0} & \textbf{100.0} & \textbf{100.0} & \textbf{100.0} & \textbf{100.0} & \textbf{100.0} & \textbf{100.0} & \textbf{99.5} & \textbf{100.0} & \textbf{96.4} & \textbf{100.0} & \textbf{64.0} & 60.0 & \textbf{93.8} \\
 & SnapKV & 88.0 & 58.0 & 2.0 & 10.0 & 2.0 & 2.0 & 10.0 & 16.0 & 95.2 & 20.0 & 92.0 & 10.0 & 18.0 & 32.6 \\
 & KVzip & \textbf{100.0} & \textbf{100.0} & \textbf{100.0} & 82.0 & 90.0 & 80.0 & 81.5 & 95.0 & 98.8 & 59.4 & 95.3 & 44.0 & 56.0 & 83.2 \\
 & FastKVzip & \textbf{100.0} & 98.0 & \textbf{100.0} & 74.0 & 88.0 & 98.0 & 67.5 & 94.0 & 99.2 & 48.4 & 97.3 & 52.0 & 54.0 & 82.3 \\
 & Attn.\ Matching & 90.0 & 96.0 & 98.0 & \textbf{100.0} & 96.0 & 98.0 & 97.5 & 98.0 & 87.2 & 57.0 & 91.3 & 60.0 & \textbf{64.0} & 87.2 \\
\midrule
\multirow{5}{*}{16$\times$} & \method & \textbf{100.0} & \textbf{100.0} & \textbf{98.0} & \textbf{100.0} & \textbf{100.0} & \textbf{78.0} & \textbf{99.5} & \textbf{99.0} & \textbf{100.0} & \textbf{95.4} & \textbf{100.0} & \textbf{60.0} & \textbf{46.0} & \textbf{90.5} \\
 & SnapKV & 62.0 & 18.0 & 2.0 & 4.0 & 0.0 & 2.0 & 10.0 & 16.0 & 94.8 & 11.0 & 89.3 & 8.0 & 16.0 & 25.6 \\
 & KVzip & \textbf{100.0} & 72.0 & 88.0 & 58.0 & 72.0 & 38.0 & 52.0 & 80.5 & 98.8 & 22.2 & 86.7 & 34.0 & 40.0 & 64.8 \\
 & FastKVzip & \textbf{100.0} & 72.0 & 66.0 & 56.0 & 74.0 & 62.0 & 34.5 & 51.0 & 97.6 & 12.4 & 86.0 & 22.0 & 44.0 & 59.8 \\
 & Attn.\ Matching & 80.0 & 80.0 & 48.0 & 68.0 & 84.0 & 16.0 & 69.0 & 74.5 & 75.6 & 44.6 & 87.3 & 52.0 & 40.0 & 63.0 \\
\bottomrule
\end{tabular}
\end{table}

%% file: tables/detail_helmet_q2507.tex
\begin{table}[!htbp]
\centering
\scriptsize
\setlength{\tabcolsep}{6pt}
\caption{HELMET at 64K per category, Qwen3-4B-Instruct-2507.}
\label{tab:detail_helmet_q2507}
\begin{tabular}{llrrrrrrrr}
\toprule
Ratio & Method & Recall & RAG & Re-rank & Cite & LongQA & Summ. & ICL & Avg. \\
\midrule
-- & Uncompressed & 99.8 & 59.2 & 22.4 & 22.4 & 38.2 & 28.1 & 86.9 & 51.0 \\
\midrule
\multirow{5}{*}{4$\times$} & \method & 99.1 & \textbf{61.8} & \textbf{34.0} & 6.4 & 38.4 & 23.1 & 85.7 & 49.8 \\
 & SnapKV & 13.8 & 38.1 & 1.9 & 7.4 & 30.1 & 22.1 & 77.6 & 27.3 \\
 & KVzip & 98.9 & 58.5 & 22.2 & 20.5 & 38.4 & \textbf{27.9} & \textbf{87.1} & \textbf{50.5} \\
 & FastKVzip & \textbf{99.6} & 58.7 & 21.3 & 17.0 & 33.7 & 26.6 & 87.0 & 49.1 \\
 & Attn.\ Matching & 71.3 & 58.6 & 16.0 & \textbf{21.7} & \textbf{38.8} & 27.5 & 86.7 & 45.8 \\
\midrule
\multirow{5}{*}{8$\times$} & \method & \textbf{98.8} & \textbf{60.7} & \textbf{29.0} & 4.1 & \textbf{38.1} & 20.5 & 84.7 & \textbf{48.0} \\
 & SnapKV & 8.8 & 33.0 & 0.6 & 4.5 & 26.9 & 17.2 & 63.6 & 22.1 \\
 & KVzip & 92.1 & 57.6 & 14.8 & 11.8 & 26.3 & 25.5 & 85.9 & 44.9 \\
 & FastKVzip & 93.9 & 54.2 & 15.8 & 5.3 & 8.7 & 17.8 & 85.3 & 40.2 \\
 & Attn.\ Matching & 57.5 & 57.1 & 14.3 & \textbf{19.5} & 37.7 & \textbf{29.0} & \textbf{86.6} & 43.1 \\
\midrule
\multirow{5}{*}{16$\times$} & \method & 78.4 & \textbf{59.0} & \textbf{20.5} & 2.0 & 32.5 & 20.1 & 81.6 & \textbf{42.0} \\
 & SnapKV & 7.7 & 28.8 & 0.6 & 3.5 & 20.8 & 12.6 & 51.2 & 17.9 \\
 & KVzip & 64.8 & 41.2 & 9.0 & 3.9 & 8.1 & 15.6 & 82.3 & 32.1 \\
 & FastKVzip & \textbf{81.4} & 40.1 & 7.8 & 1.7 & 8.1 & 12.9 & 81.0 & 33.3 \\
 & Attn.\ Matching & 34.5 & 50.5 & 7.7 & \textbf{17.1} & \textbf{37.5} & \textbf{26.7} & \textbf{85.0} & 37.0 \\
\bottomrule
\end{tabular}
\end{table}

%% file: tables/detail_longbench_q2507.tex
\begin{table}[!htbp]
\centering
\scriptsize
\setlength{\tabcolsep}{3.6pt}
\caption{LongBench per task, Qwen3-4B-Instruct-2507.}
\label{tab:detail_longbench_q2507}
\begin{tabular}{llrrrrrrrrrrrrrrr}
\toprule
Ratio & Method & \multicolumn{1}{c}{\rlap{\rotatebox{55}{2wikimqa}}} & \multicolumn{1}{c}{\rlap{\rotatebox{55}{gov\_report}}} & \multicolumn{1}{c}{\rlap{\rotatebox{55}{hotpotqa}}} & \multicolumn{1}{c}{\rlap{\rotatebox{55}{multifieldqa}}} & \multicolumn{1}{c}{\rlap{\rotatebox{55}{musique}}} & \multicolumn{1}{c}{\rlap{\rotatebox{55}{narrativeqa}}} & \multicolumn{1}{c}{\rlap{\rotatebox{55}{passage\_count}}} & \multicolumn{1}{c}{\rlap{\rotatebox{55}{passage\_retrieval}}} & \multicolumn{1}{c}{\rlap{\rotatebox{55}{qasper}}} & \multicolumn{1}{c}{\rlap{\rotatebox{55}{qmsum}}} & \multicolumn{1}{c}{\rlap{\rotatebox{55}{repobench-p}}} & \multicolumn{1}{c}{\rlap{\rotatebox{55}{samsum}}} & \multicolumn{1}{c}{\rlap{\rotatebox{55}{trec}}} & \multicolumn{1}{c}{\rlap{\rotatebox{55}{triviaqa}}} & \multicolumn{1}{c}{\rlap{\rotatebox{55}{Avg.}}} \\
\midrule
-- & Uncompressed & 43.4 & 30.7 & 58.8 & 49.9 & 24.5 & 27.0 & 1.5 & 100.0 & 44.6 & 22.4 & 55.6 & 45.3 & 73.5 & 87.9 & 47.5 \\
\midrule
\multirow{5}{*}{4$\times$} & \method & \textbf{50.8} & \textbf{33.0} & \textbf{60.8} & \textbf{53.2} & \textbf{33.3} & \textbf{31.3} & 2.5 & \textbf{100.0} & \textbf{48.3} & \textbf{26.1} & \textbf{61.7} & 44.1 & \textbf{77.0} & \textbf{88.4} & \textbf{50.7} \\
 & SnapKV & 31.2 & 28.6 & 47.9 & 33.6 & 14.8 & 23.5 & 0.8 & 92.0 & 33.0 & 20.8 & 54.8 & \textbf{45.7} & 63.0 & 84.7 & 41.0 \\
 & KVzip & 46.5 & 30.0 & 59.6 & 50.4 & 24.5 & 25.8 & 1.2 & \textbf{100.0} & 44.4 & 22.9 & 57.3 & 44.8 & 76.0 & 88.2 & 48.0 \\
 & FastKVzip & 45.1 & 30.6 & 59.9 & 51.0 & 24.4 & 27.4 & \textbf{3.2} & \textbf{100.0} & 44.7 & 22.6 & 57.7 & 44.4 & 74.5 & 86.9 & 48.0 \\
 & Attn.\ Matching & 43.0 & 30.9 & 56.8 & 50.7 & 24.5 & 27.5 & 1.8 & \textbf{100.0} & 43.2 & 23.0 & 55.1 & 44.9 & 73.0 & 84.3 & 47.0 \\
\midrule
\multirow{5}{*}{8$\times$} & \method & \textbf{51.0} & \textbf{33.0} & \textbf{60.3} & 52.4 & \textbf{29.4} & \textbf{30.7} & 2.0 & \textbf{100.0} & \textbf{47.0} & \textbf{26.3} & \textbf{61.2} & 42.7 & \textbf{77.5} & \textbf{87.9} & \textbf{50.1} \\
 & SnapKV & 27.7 & 27.0 & 39.2 & 31.8 & 13.3 & 19.8 & 0.5 & 61.5 & 29.1 & 19.4 & 55.3 & \textbf{44.7} & 61.0 & 82.7 & 36.6 \\
 & KVzip & 46.2 & 29.0 & 55.8 & 51.5 & 22.1 & 23.6 & \textbf{5.5} & 82.5 & 41.2 & 22.6 & 58.0 & 43.3 & 73.5 & 83.0 & 45.6 \\
 & FastKVzip & 40.6 & 29.0 & 53.9 & \textbf{52.7} & 17.4 & 25.4 & \textbf{5.5} & 78.5 & 42.7 & 22.6 & 59.4 & 43.7 & 72.0 & 83.4 & 44.8 \\
 & Attn.\ Matching & 42.1 & 30.7 & 57.2 & 51.2 & 25.7 & 26.7 & 1.2 & 83.5 & 41.6 & 22.6 & 54.2 & 44.6 & 73.5 & 84.2 & 45.7 \\
\midrule
\multirow{5}{*}{16$\times$} & \method & \textbf{46.9} & \textbf{32.8} & \textbf{58.0} & \textbf{50.4} & \textbf{29.1} & \textbf{29.3} & \textbf{5.0} & \textbf{100.0} & \textbf{45.4} & \textbf{25.8} & \textbf{62.2} & 44.2 & \textbf{71.5} & \textbf{86.2} & \textbf{49.1} \\
 & SnapKV & 26.7 & 26.0 & 34.7 & 27.6 & 10.0 & 15.2 & 1.6 & 33.2 & 24.2 & 18.6 & 56.0 & 43.6 & 59.0 & 79.5 & 32.6 \\
 & KVzip & 27.8 & 26.4 & 43.2 & 41.9 & 11.2 & 21.2 & 3.5 & 34.5 & 32.8 & 21.4 & 58.3 & 42.6 & 67.0 & 66.8 & 35.6 \\
 & FastKVzip & 38.4 & 25.9 & 44.0 & 45.1 & 12.3 & 21.9 & \textbf{5.0} & 25.0 & 33.9 & 21.6 & 58.2 & 42.9 & 65.0 & 80.9 & 37.1 \\
 & Attn.\ Matching & 43.0 & 30.2 & 55.5 & 46.4 & 25.5 & 25.5 & 1.0 & 53.5 & 41.5 & 22.5 & 53.4 & \textbf{44.5} & 70.5 & 83.3 & 42.6 \\
\bottomrule
\end{tabular}
\end{table}

%% file: tables/detail_ruler_q35.tex
\begin{table}[!htbp]
\centering
\scriptsize
\setlength{\tabcolsep}{3.6pt}
\caption{RULER at 64K per task, Qwen3.5-4B.}
\label{tab:detail_ruler_q35}
\begin{tabular}{llrrrrrrrrrrrrrr}
\toprule
Ratio & Method & \multicolumn{1}{c}{\rlap{\rotatebox{55}{Single 1}}} & \multicolumn{1}{c}{\rlap{\rotatebox{55}{Single 2}}} & \multicolumn{1}{c}{\rlap{\rotatebox{55}{Single 3}}} & \multicolumn{1}{c}{\rlap{\rotatebox{55}{Multi-key 1}}} & \multicolumn{1}{c}{\rlap{\rotatebox{55}{Multi-key 2}}} & \multicolumn{1}{c}{\rlap{\rotatebox{55}{Multi-key 3}}} & \multicolumn{1}{c}{\rlap{\rotatebox{55}{Multi-value}}} & \multicolumn{1}{c}{\rlap{\rotatebox{55}{Multi-query}}} & \multicolumn{1}{c}{\rlap{\rotatebox{55}{Var.\ tracking}}} & \multicolumn{1}{c}{\rlap{\rotatebox{55}{Common words}}} & \multicolumn{1}{c}{\rlap{\rotatebox{55}{Frequent words}}} & \multicolumn{1}{c}{\rlap{\rotatebox{55}{QA 1}}} & \multicolumn{1}{c}{\rlap{\rotatebox{55}{QA 2}}} & \multicolumn{1}{c}{\rlap{\rotatebox{55}{Avg.}}} \\
\midrule
-- & Uncompressed & 100.0 & 100.0 & 100.0 & 100.0 & 100.0 & 100.0 & 100.0 & 100.0 & 100.0 & 100.0 & 100.0 & 86.0 & 66.0 & 96.3 \\
\midrule
\multirow{5}{*}{4$\times$} & \method & \textbf{100.0} & \textbf{100.0} & \textbf{100.0} & \textbf{100.0} & \textbf{100.0} & \textbf{100.0} & \textbf{99.5} & \textbf{100.0} & \textbf{100.0} & \textbf{100.0} & \textbf{100.0} & \textbf{78.0} & \textbf{62.0} & \textbf{95.3} \\
 & SnapKV & \textbf{100.0} & 28.0 & 2.0 & 16.0 & 18.0 & 26.0 & 62.5 & 27.5 & 99.6 & 82.2 & 97.3 & 18.0 & 38.0 & 47.3 \\
 & KVzip & \textbf{100.0} & 98.0 & 92.0 & 98.0 & \textbf{100.0} & 84.0 & 83.5 & 98.5 & \textbf{100.0} & 93.4 & 75.3 & 52.0 & 52.0 & 86.7 \\
 & FastKVzip & \textbf{100.0} & \textbf{100.0} & 98.0 & \textbf{100.0} & 96.0 & \textbf{100.0} & 76.5 & 98.5 & \textbf{100.0} & 83.8 & 78.0 & 32.0 & 48.0 & 85.4 \\
 & Attn.\ Matching & \textbf{100.0} & 96.0 & 4.0 & 94.0 & \textbf{100.0} & 70.0 & 86.5 & 90.0 & 88.4 & 90.6 & 85.3 & 66.0 & 52.0 & 78.7 \\
\midrule
\multirow{5}{*}{8$\times$} & \method & \textbf{100.0} & \textbf{100.0} & \textbf{98.0} & \textbf{100.0} & \textbf{96.0} & \textbf{56.0} & \textbf{100.0} & \textbf{100.0} & \textbf{100.0} & \textbf{99.6} & \textbf{100.0} & \textbf{68.0} & \textbf{66.0} & \textbf{91.0} \\
 & SnapKV & \textbf{100.0} & 12.0 & 2.0 & 10.0 & 14.0 & 12.0 & 40.5 & 22.5 & 98.8 & 79.2 & 93.3 & 10.0 & 24.0 & 39.9 \\
 & KVzip & \textbf{100.0} & 56.0 & 12.0 & 60.0 & 38.0 & 14.0 & 38.5 & 45.5 & \textbf{100.0} & 44.2 & 84.7 & 16.0 & 20.0 & 48.4 \\
 & FastKVzip & \textbf{100.0} & 32.0 & 10.0 & 12.0 & 84.0 & 46.0 & 9.5 & 16.0 & \textbf{100.0} & 40.6 & 69.3 & 12.0 & 18.0 & 42.3 \\
 & Attn.\ Matching & \textbf{100.0} & 64.0 & 2.0 & 58.0 & 50.0 & 6.0 & 44.5 & 45.5 & 82.0 & 70.6 & 84.7 & 54.0 & 46.0 & 54.4 \\
\midrule
\multirow{5}{*}{16$\times$} & \method & \textbf{100.0} & \textbf{100.0} & \textbf{100.0} & \textbf{100.0} & \textbf{44.0} & 8.0 & \textbf{100.0} & \textbf{100.0} & \textbf{100.0} & \textbf{99.2} & \textbf{100.0} & \textbf{58.0} & \textbf{50.0} & \textbf{81.5} \\
 & SnapKV & \textbf{100.0} & 6.0 & 2.0 & 6.0 & 8.0 & \textbf{12.0} & 27.0 & 18.0 & 96.8 & 64.0 & 88.0 & 6.0 & 26.0 & 35.4 \\
 & KVzip & \textbf{100.0} & 2.0 & 2.0 & 6.0 & 6.0 & 6.0 & 4.5 & 4.5 & \textbf{100.0} & 37.2 & 82.0 & 8.0 & 22.0 & 29.2 \\
 & FastKVzip & \textbf{100.0} & 0.0 & 2.0 & 2.0 & 14.0 & 6.0 & 2.0 & 4.0 & \textbf{100.0} & 20.0 & 84.0 & 10.0 & 20.0 & 28.0 \\
 & Attn.\ Matching & \textbf{100.0} & 40.0 & 2.0 & 38.0 & 6.0 & 6.0 & 19.0 & 28.5 & 82.0 & 31.8 & 80.0 & 22.0 & 32.0 & 37.5 \\
\bottomrule
\end{tabular}
\end{table}

%% file: tables/detail_helmet_q35.tex
\begin{table}[!htbp]
\centering
\scriptsize
\setlength{\tabcolsep}{6pt}
\caption{HELMET at 64K per category, Qwen3.5-4B.}
\label{tab:detail_helmet_q35}
\begin{tabular}{llrrrrrrrr}
\toprule
Ratio & Method & Recall & RAG & Re-rank & Cite & LongQA & Summ. & ICL & Avg. \\
\midrule
-- & Uncompressed & 98.8 & 52.1 & 41.8 & 19.7 & 47.7 & 30.0 & 72.8 & 51.8 \\
\midrule
\multirow{5}{*}{4$\times$} & \method & \textbf{99.5} & \textbf{64.0} & \textbf{32.2} & 5.5 & 42.4 & 21.9 & \textbf{84.8} & \textbf{50.1} \\
 & SnapKV & 17.9 & 25.2 & 4.1 & \textbf{10.4} & 36.8 & 23.0 & 65.9 & 26.2 \\
 & KVzip & 86.6 & 27.8 & 13.9 & 5.0 & 8.0 & 15.9 & 76.2 & 33.3 \\
 & FastKVzip & 95.2 & 25.4 & 9.3 & 4.3 & 6.7 & 15.1 & 81.5 & 33.9 \\
 & Attn.\ Matching & 58.8 & 38.3 & 17.9 & \textbf{10.4} & \textbf{46.3} & \textbf{27.5} & 59.4 & 36.9 \\
\midrule
\multirow{5}{*}{8$\times$} & \method & \textbf{69.8} & \textbf{61.4} & \textbf{33.9} & \textbf{19.4} & 35.9 & 19.9 & \textbf{80.8} & \textbf{45.9} \\
 & SnapKV & 10.2 & 19.1 & 1.9 & 5.9 & 33.6 & 19.8 & 55.7 & 20.9 \\
 & KVzip & 30.9 & 10.0 & 0.6 & 2.8 & 3.9 & 10.0 & 57.7 & 16.5 \\
 & FastKVzip & 42.7 & 8.5 & 1.6 & 1.1 & 3.5 & 6.2 & 78.5 & 20.3 \\
 & Attn.\ Matching & 33.1 & 31.7 & 9.0 & 12.5 & \textbf{45.3} & \textbf{26.5} & 55.0 & 30.5 \\
\midrule
\multirow{5}{*}{16$\times$} & \method & \textbf{38.4} & \textbf{60.0} & \textbf{22.3} & \textbf{13.6} & \textbf{41.8} & 19.6 & \textbf{77.9} & \textbf{39.1} \\
 & SnapKV & 8.5 & 13.4 & 1.4 & 4.6 & 28.7 & 14.0 & 46.4 & 16.7 \\
 & KVzip & 4.7 & 9.1 & 0.4 & 1.0 & 3.3 & 3.6 & 40.6 & 9.0 \\
 & FastKVzip & 8.9 & 6.1 & 0.2 & 0.9 & 3.0 & 4.7 & 66.8 & 12.9 \\
 & Attn.\ Matching & 24.7 & 20.8 & 9.0 & 12.4 & 40.6 & \textbf{24.8} & 52.0 & 26.3 \\
\bottomrule
\end{tabular}
\end{table}

%% file: tables/detail_longbench_q35.tex
\begin{table}[!htbp]
\centering
\scriptsize
\setlength{\tabcolsep}{3.6pt}
\caption{LongBench per task, Qwen3.5-4B.}
\label{tab:detail_longbench_q35}
\begin{tabular}{llrrrrrrrrrrrrrrr}
\toprule
Ratio & Method & \multicolumn{1}{c}{\rlap{\rotatebox{55}{2wikimqa}}} & \multicolumn{1}{c}{\rlap{\rotatebox{55}{gov\_report}}} & \multicolumn{1}{c}{\rlap{\rotatebox{55}{hotpotqa}}} & \multicolumn{1}{c}{\rlap{\rotatebox{55}{multifieldqa}}} & \multicolumn{1}{c}{\rlap{\rotatebox{55}{musique}}} & \multicolumn{1}{c}{\rlap{\rotatebox{55}{narrativeqa}}} & \multicolumn{1}{c}{\rlap{\rotatebox{55}{passage\_count}}} & \multicolumn{1}{c}{\rlap{\rotatebox{55}{passage\_retrieval}}} & \multicolumn{1}{c}{\rlap{\rotatebox{55}{qasper}}} & \multicolumn{1}{c}{\rlap{\rotatebox{55}{qmsum}}} & \multicolumn{1}{c}{\rlap{\rotatebox{55}{repobench-p}}} & \multicolumn{1}{c}{\rlap{\rotatebox{55}{samsum}}} & \multicolumn{1}{c}{\rlap{\rotatebox{55}{trec}}} & \multicolumn{1}{c}{\rlap{\rotatebox{55}{triviaqa}}} & \multicolumn{1}{c}{\rlap{\rotatebox{55}{Avg.}}} \\
\midrule
-- & Uncompressed & 57.7 & 31.8 & 64.7 & 58.2 & 45.3 & 30.6 & 8.5 & 92.4 & 45.8 & 21.9 & 45.3 & 2.5 & 64.5 & 82.1 & 46.5 \\
\midrule
\multirow{5}{*}{4$\times$} & \method & \textbf{65.0} & \textbf{35.1} & \textbf{63.7} & 52.6 & \textbf{40.7} & 28.9 & 4.0 & \textbf{100.0} & \textbf{43.5} & \textbf{24.7} & \textbf{58.6} & \textbf{43.2} & \textbf{70.0} & \textbf{88.8} & \textbf{51.3} \\
 & SnapKV & 42.4 & 30.5 & 54.1 & 38.9 & 28.2 & 25.1 & 8.5 & 67.5 & 36.0 & 20.0 & 41.0 & 3.0 & 56.5 & 75.3 & 37.7 \\
 & KVzip & 40.5 & 29.4 & 49.0 & 48.2 & 25.7 & 24.8 & \textbf{13.0} & 58.5 & 36.5 & 20.9 & 37.9 & 19.8 & 56.5 & 68.0 & 37.8 \\
 & FastKVzip & 51.2 & 29.2 & 53.7 & \textbf{52.7} & 24.2 & 25.1 & 9.0 & 48.5 & 36.8 & 20.6 & 42.8 & 5.1 & 67.0 & 76.0 & 38.7 \\
 & Attn.\ Matching & 49.9 & 31.1 & 60.7 & 51.4 & 38.8 & \textbf{29.9} & 10.2 & 49.3 & 40.6 & 21.6 & 39.7 & 1.1 & 62.5 & 61.2 & 39.2 \\
\midrule
\multirow{5}{*}{8$\times$} & \method & \textbf{60.8} & \textbf{33.3} & \textbf{65.0} & \textbf{50.9} & \textbf{36.0} & 26.9 & 6.5 & \textbf{100.0} & \textbf{42.5} & \textbf{23.1} & \textbf{59.3} & \textbf{42.4} & \textbf{72.5} & \textbf{89.2} & \textbf{50.6} \\
 & SnapKV & 36.2 & 28.9 & 44.5 & 33.0 & 21.9 & 25.4 & 9.0 & 47.2 & 30.8 & 18.4 & 36.8 & 3.6 & 52.5 & 69.5 & 32.7 \\
 & KVzip & 32.8 & 26.1 & 34.1 & 31.6 & 11.7 & 17.3 & 8.5 & 25.3 & 31.0 & 17.9 & 33.6 & 12.8 & 49.5 & 43.6 & 26.8 \\
 & FastKVzip & 42.2 & 25.9 & 45.0 & 41.0 & 14.2 & 20.4 & 6.5 & 31.5 & 29.4 & 18.4 & 40.8 & 5.0 & 62.5 & 69.1 & 32.3 \\
 & Attn.\ Matching & 48.0 & 30.4 & 55.2 & 47.1 & 32.0 & \textbf{29.0} & \textbf{9.7} & 30.8 & 39.3 & 21.3 & 33.4 & 0.6 & 62.5 & 60.1 & 35.7 \\
\midrule
\multirow{5}{*}{16$\times$} & \method & \textbf{62.6} & \textbf{32.6} & \textbf{61.3} & \textbf{49.3} & \textbf{41.1} & \textbf{27.9} & 1.5 & \textbf{100.0} & \textbf{40.8} & \textbf{23.2} & \textbf{58.6} & \textbf{43.0} & \textbf{65.5} & \textbf{90.2} & \textbf{49.8} \\
 & SnapKV & 29.7 & 27.8 & 39.4 & 27.8 & 17.2 & 21.9 & \textbf{10.0} & 35.8 & 27.9 & 17.0 & 36.3 & 4.4 & 47.5 & 62.5 & 28.9 \\
 & KVzip & 26.8 & 25.5 & 29.5 & 26.0 & 10.6 & 14.0 & 8.0 & 15.0 & 25.3 & 17.0 & 31.8 & 11.1 & 44.0 & 36.0 & 22.9 \\
 & FastKVzip & 38.6 & 25.0 & 40.0 & 31.4 & 9.6 & 18.4 & 6.0 & 29.0 & 25.6 & 18.1 & 38.8 & 4.5 & 62.0 & 65.0 & 29.4 \\
 & Attn.\ Matching & 45.6 & 29.4 & 49.9 & 40.4 & 26.9 & 26.7 & 8.2 & 15.1 & 33.9 & 20.2 & 29.3 & 0.6 & 60.5 & 54.2 & 31.5 \\
\bottomrule
\end{tabular}
\end{table}

%% file: tables/detail_ruler_n4b.tex
\begin{table}[!htbp]
\centering
\scriptsize
\setlength{\tabcolsep}{3.6pt}
\caption{RULER at 64K per task, Nemotron-3-Nano-4B.}
\label{tab:detail_ruler_n4b}
\begin{tabular}{llrrrrrrrrrrrrrr}
\toprule
Ratio & Method & \multicolumn{1}{c}{\rlap{\rotatebox{55}{Single 1}}} & \multicolumn{1}{c}{\rlap{\rotatebox{55}{Single 2}}} & \multicolumn{1}{c}{\rlap{\rotatebox{55}{Single 3}}} & \multicolumn{1}{c}{\rlap{\rotatebox{55}{Multi-key 1}}} & \multicolumn{1}{c}{\rlap{\rotatebox{55}{Multi-key 2}}} & \multicolumn{1}{c}{\rlap{\rotatebox{55}{Multi-key 3}}} & \multicolumn{1}{c}{\rlap{\rotatebox{55}{Multi-value}}} & \multicolumn{1}{c}{\rlap{\rotatebox{55}{Multi-query}}} & \multicolumn{1}{c}{\rlap{\rotatebox{55}{Var.\ tracking}}} & \multicolumn{1}{c}{\rlap{\rotatebox{55}{Common words}}} & \multicolumn{1}{c}{\rlap{\rotatebox{55}{Frequent words}}} & \multicolumn{1}{c}{\rlap{\rotatebox{55}{QA 1}}} & \multicolumn{1}{c}{\rlap{\rotatebox{55}{QA 2}}} & \multicolumn{1}{c}{\rlap{\rotatebox{55}{Avg.}}} \\
\midrule
-- & Uncompressed & 100.0 & 100.0 & 100.0 & 100.0 & 98.0 & 100.0 & 100.0 & 100.0 & 100.0 & 97.4 & 91.3 & 56.0 & 64.0 & 92.8 \\
\midrule
\multirow{5}{*}{4$\times$} & \method & \textbf{100.0} & \textbf{100.0} & \textbf{100.0} & \textbf{100.0} & \textbf{100.0} & \textbf{100.0} & \textbf{100.0} & \textbf{100.0} & \textbf{100.0} & \textbf{98.0} & \textbf{97.3} & \textbf{58.0} & \textbf{58.0} & \textbf{93.2} \\
 & SnapKV & \textbf{100.0} & 0.0 & 0.0 & 6.0 & 10.0 & 2.0 & 9.0 & 33.0 & 93.6 & 96.8 & 86.7 & 10.0 & 22.0 & 36.1 \\
 & KVzip & \textbf{100.0} & \textbf{100.0} & \textbf{100.0} & 92.0 & 90.0 & \textbf{100.0} & 99.5 & \textbf{100.0} & 98.4 & 96.4 & 84.7 & 28.0 & 54.0 & 87.9 \\
 & FastKVzip & \textbf{100.0} & \textbf{100.0} & \textbf{100.0} & \textbf{100.0} & 90.0 & \textbf{100.0} & \textbf{100.0} & 99.5 & \textbf{100.0} & 97.0 & 82.7 & 32.0 & 50.0 & 88.6 \\
 & Attn.\ Matching & 98.0 & \textbf{100.0} & 94.0 & \textbf{100.0} & 70.0 & 6.0 & 99.0 & 98.5 & 67.2 & 94.2 & 88.0 & 20.0 & 42.0 & 75.1 \\
\midrule
\multirow{5}{*}{8$\times$} & \method & \textbf{100.0} & \textbf{100.0} & \textbf{100.0} & \textbf{100.0} & \textbf{100.0} & \textbf{92.0} & \textbf{98.5} & \textbf{100.0} & \textbf{99.2} & 91.0 & \textbf{92.7} & \textbf{42.0} & \textbf{48.0} & \textbf{89.5} \\
 & SnapKV & \textbf{100.0} & 0.0 & 0.0 & 6.0 & 4.0 & 2.0 & 8.0 & 13.0 & 87.2 & 96.8 & 80.0 & 10.0 & 22.0 & 33.0 \\
 & KVzip & \textbf{100.0} & \textbf{100.0} & 96.0 & 52.0 & 82.0 & 58.0 & 82.5 & 86.5 & 98.4 & 95.2 & 76.7 & 8.0 & 36.0 & 74.7 \\
 & FastKVzip & \textbf{100.0} & 88.0 & 92.0 & 72.0 & 46.0 & 46.0 & 84.0 & 77.0 & 98.4 & \textbf{97.0} & 62.0 & 18.0 & 36.0 & 70.5 \\
 & Attn.\ Matching & \textbf{100.0} & \textbf{100.0} & 92.0 & 96.0 & 14.0 & 0.0 & 97.5 & 95.5 & 63.2 & 94.8 & 91.3 & 20.0 & 36.0 & 69.3 \\
\midrule
\multirow{5}{*}{16$\times$} & \method & \textbf{100.0} & \textbf{100.0} & \textbf{100.0} & \textbf{98.0} & \textbf{70.0} & \textbf{0.0} & \textbf{99.0} & \textbf{99.0} & 98.0 & 90.0 & \textbf{95.3} & \textbf{28.0} & \textbf{32.0} & \textbf{77.6} \\
 & SnapKV & \textbf{100.0} & 0.0 & 0.0 & 4.0 & 2.0 & \textbf{0.0} & 8.0 & 12.0 & 82.4 & \textbf{96.4} & 74.0 & 12.0 & 22.0 & 31.8 \\
 & KVzip & \textbf{100.0} & 64.0 & 62.0 & 48.0 & 46.0 & \textbf{0.0} & 29.5 & 63.0 & \textbf{98.4} & 81.8 & 53.3 & 10.0 & 18.0 & 51.8 \\
 & FastKVzip & \textbf{100.0} & 24.0 & 18.0 & 14.0 & 16.0 & \textbf{0.0} & 10.0 & 35.0 & 96.4 & 88.8 & 48.0 & 10.0 & 18.0 & 36.8 \\
 & Attn.\ Matching & 98.0 & 96.0 & 72.0 & 94.0 & 6.0 & \textbf{0.0} & 96.0 & 94.0 & 48.8 & 95.2 & 90.0 & 12.0 & 30.0 & 64.0 \\
\bottomrule
\end{tabular}
\end{table}

%% file: tables/detail_helmet_n4b.tex
\begin{table}[!htbp]
\centering
\scriptsize
\setlength{\tabcolsep}{6pt}
\caption{HELMET at 64K per category, Nemotron-3-Nano-4B.}
\label{tab:detail_helmet_n4b}
\begin{tabular}{llrrrrrrrr}
\toprule
Ratio & Method & Recall & RAG & Re-rank & Cite & LongQA & Summ. & ICL & Avg. \\
\midrule
-- & Uncompressed & 99.8 & 60.3 & 2.2 & 18.9 & 42.1 & 18.1 & 2.6 & 34.8 \\
\midrule
\multirow{5}{*}{4$\times$} & \method & \textbf{100.0} & \textbf{56.0} & \textbf{4.2} & 3.9 & 38.7 & 15.0 & \textbf{73.2} & \textbf{41.6} \\
 & SnapKV & 15.5 & 43.4 & 0.0 & 5.4 & 33.5 & 14.1 & 0.6 & 16.1 \\
 & KVzip & 98.4 & 54.2 & 0.0 & 3.0 & 40.3 & 16.7 & 1.2 & 30.6 \\
 & FastKVzip & 98.0 & 52.3 & 0.0 & 1.3 & 35.6 & 16.1 & 0.8 & 29.2 \\
 & Attn.\ Matching & 40.6 & 53.3 & 0.8 & \textbf{13.4} & \textbf{40.4} & \textbf{18.7} & 1.8 & 24.2 \\
\midrule
\multirow{5}{*}{8$\times$} & \method & \textbf{91.1} & \textbf{50.0} & \textbf{2.7} & 1.5 & 36.9 & 15.0 & \textbf{66.5} & \textbf{37.7} \\
 & SnapKV & 9.2 & 37.4 & 0.0 & 3.6 & 27.4 & 10.3 & 0.4 & 12.6 \\
 & KVzip & 76.9 & 39.5 & 0.0 & 0.6 & 28.7 & 12.8 & 0.2 & 22.7 \\
 & FastKVzip & 71.4 & 41.2 & 0.0 & 1.1 & 28.5 & 7.7 & 0.2 & 21.4 \\
 & Attn.\ Matching & 26.1 & 48.2 & 0.4 & \textbf{8.4} & \textbf{37.4} & \textbf{19.0} & 1.6 & 20.2 \\
\midrule
\multirow{5}{*}{16$\times$} & \method & \textbf{46.5} & 43.2 & \textbf{0.5} & 2.0 & 33.1 & 17.3 & \textbf{58.9} & \textbf{28.8} \\
 & SnapKV & 7.8 & 33.6 & 0.0 & 1.9 & 23.9 & 9.6 & 0.3 & 11.0 \\
 & KVzip & 29.4 & 31.5 & 0.0 & 0.5 & 23.6 & 7.4 & 0.2 & 13.2 \\
 & FastKVzip & 26.4 & 35.8 & 0.0 & 0.6 & 24.8 & 5.7 & 0.1 & 13.3 \\
 & Attn.\ Matching & 23.2 & \textbf{45.8} & 0.0 & \textbf{4.9} & \textbf{36.2} & \textbf{18.2} & 0.5 & 18.4 \\
\bottomrule
\end{tabular}
\end{table}

%% file: tables/detail_longbench_n4b.tex
\begin{table}[!htbp]
\centering
\scriptsize
\setlength{\tabcolsep}{3.6pt}
\caption{LongBench per task, Nemotron-3-Nano-4B.}
\label{tab:detail_longbench_n4b}
\begin{tabular}{llrrrrrrrrrrrrrrr}
\toprule
Ratio & Method & \multicolumn{1}{c}{\rlap{\rotatebox{55}{2wikimqa}}} & \multicolumn{1}{c}{\rlap{\rotatebox{55}{gov\_report}}} & \multicolumn{1}{c}{\rlap{\rotatebox{55}{hotpotqa}}} & \multicolumn{1}{c}{\rlap{\rotatebox{55}{multifieldqa}}} & \multicolumn{1}{c}{\rlap{\rotatebox{55}{musique}}} & \multicolumn{1}{c}{\rlap{\rotatebox{55}{narrativeqa}}} & \multicolumn{1}{c}{\rlap{\rotatebox{55}{passage\_count}}} & \multicolumn{1}{c}{\rlap{\rotatebox{55}{passage\_retrieval}}} & \multicolumn{1}{c}{\rlap{\rotatebox{55}{qasper}}} & \multicolumn{1}{c}{\rlap{\rotatebox{55}{qmsum}}} & \multicolumn{1}{c}{\rlap{\rotatebox{55}{repobench-p}}} & \multicolumn{1}{c}{\rlap{\rotatebox{55}{samsum}}} & \multicolumn{1}{c}{\rlap{\rotatebox{55}{trec}}} & \multicolumn{1}{c}{\rlap{\rotatebox{55}{triviaqa}}} & \multicolumn{1}{c}{\rlap{\rotatebox{55}{Avg.}}} \\
\midrule
-- & Uncompressed & 59.3 & 28.6 & 67.6 & 48.5 & 40.1 & 24.5 & 3.5 & 70.0 & 39.7 & 21.3 & 54.8 & 13.0 & 65.5 & 84.7 & 44.4 \\
\midrule
\multirow{5}{*}{4$\times$} & \method & \textbf{59.8} & \textbf{32.1} & \textbf{65.5} & \textbf{47.3} & \textbf{36.2} & \textbf{25.0} & 1.0 & \textbf{88.5} & \textbf{41.2} & \textbf{24.1} & 54.3 & \textbf{35.0} & \textbf{68.5} & \textbf{87.8} & \textbf{47.6} \\
 & SnapKV & 43.5 & 27.2 & 56.0 & 33.1 & 26.9 & 20.4 & \textbf{5.0} & 44.5 & 30.2 & 19.5 & 53.4 & 14.2 & 54.0 & 83.9 & 36.6 \\
 & KVzip & 47.2 & 28.6 & 60.0 & 44.8 & 33.2 & 21.1 & 3.0 & 15.0 & 33.4 & 21.1 & \textbf{54.8} & 15.7 & 54.5 & 85.5 & 37.0 \\
 & FastKVzip & 52.9 & 27.1 & 58.2 & 44.1 & 29.7 & 20.2 & 2.5 & 29.5 & 34.5 & 21.0 & 54.1 & 15.8 & 61.0 & 84.2 & 38.2 \\
 & Attn.\ Matching & 48.6 & 27.6 & 57.9 & 40.3 & 30.9 & 21.8 & 3.5 & 23.0 & 34.1 & 21.6 & 54.1 & 13.5 & 58.5 & 83.7 & 37.1 \\
\midrule
\multirow{5}{*}{8$\times$} & \method & \textbf{53.8} & \textbf{31.8} & \textbf{60.7} & \textbf{44.9} & \textbf{32.0} & \textbf{26.4} & 0.5 & \textbf{74.5} & \textbf{41.3} & \textbf{23.3} & \textbf{55.0} & \textbf{36.9} & \textbf{67.0} & \textbf{86.4} & \textbf{45.3} \\
 & SnapKV & 37.8 & 26.3 & 46.6 & 27.5 & 22.2 & 19.4 & \textbf{4.0} & 27.5 & 27.8 & 19.4 & 53.0 & 14.0 & 47.0 & 82.4 & 32.5 \\
 & KVzip & 42.2 & 24.7 & 43.6 & 33.4 & 17.9 & 16.6 & 2.5 & 11.5 & 25.5 & 19.6 & 52.4 & 18.8 & 46.5 & 82.7 & 31.3 \\
 & FastKVzip & 47.4 & 23.7 & 51.7 & 34.2 & 16.8 & 16.5 & 2.0 & 17.5 & 30.3 & 19.6 & 53.0 & 16.8 & 57.0 & 78.7 & 33.2 \\
 & Attn.\ Matching & 39.7 & 26.0 & 53.0 & 34.5 & 25.2 & 20.3 & 3.5 & 18.5 & 31.9 & 20.7 & 53.5 & 14.6 & 51.5 & 81.5 & 33.9 \\
\midrule
\multirow{5}{*}{16$\times$} & \method & \textbf{51.7} & \textbf{30.6} & \textbf{59.7} & \textbf{41.6} & \textbf{27.7} & \textbf{24.4} & 0.5 & \textbf{34.0} & \textbf{36.8} & \textbf{23.0} & \textbf{55.1} & \textbf{34.2} & \textbf{65.5} & \textbf{86.4} & \textbf{40.8} \\
 & SnapKV & 34.1 & 25.4 & 37.1 & 24.0 & 19.1 & 15.3 & \textbf{3.5} & 18.5 & 25.6 & 18.9 & 53.2 & 14.4 & 42.5 & 79.4 & 29.3 \\
 & KVzip & 36.4 & 23.6 & 34.9 & 26.3 & 12.4 & 12.8 & 2.0 & 10.0 & 21.7 & 19.3 & 51.4 & 15.9 & 41.5 & 76.8 & 27.5 \\
 & FastKVzip & 40.1 & 23.0 & 44.3 & 27.7 & 13.6 & 13.3 & 2.0 & 15.5 & 27.5 & 19.1 & 53.4 & 13.4 & 48.5 & 68.3 & 29.3 \\
 & Attn.\ Matching & 41.2 & 25.2 & 51.3 & 28.8 & 22.2 & 20.6 & 3.0 & 14.5 & 28.5 & 20.4 & 52.2 & 15.5 & 48.0 & 77.9 & 32.1 \\
\bottomrule
\end{tabular}
\end{table}

%% file: tables/length_ruler.tex
\begin{table}[!htbp]
\centering
\scriptsize
\setlength{\tabcolsep}{3.6pt}
\caption{RULER per task at each context length on Qwen3.5-4B, with \method\ at 4$\times$ compression ratio trained on 64K-token sequences. The 64K rows are the runs of Figure~\ref{fig:main}.}
\label{tab:length_ruler}
\begin{tabular}{llrrrrrrrrrrrrrr}
\toprule
Length & Method & \multicolumn{1}{c}{\rlap{\rotatebox{55}{Single 1}}} & \multicolumn{1}{c}{\rlap{\rotatebox{55}{Single 2}}} & \multicolumn{1}{c}{\rlap{\rotatebox{55}{Single 3}}} & \multicolumn{1}{c}{\rlap{\rotatebox{55}{Multi-key 1}}} & \multicolumn{1}{c}{\rlap{\rotatebox{55}{Multi-key 2}}} & \multicolumn{1}{c}{\rlap{\rotatebox{55}{Multi-key 3}}} & \multicolumn{1}{c}{\rlap{\rotatebox{55}{Multi-value}}} & \multicolumn{1}{c}{\rlap{\rotatebox{55}{Multi-query}}} & \multicolumn{1}{c}{\rlap{\rotatebox{55}{Var.\ tracking}}} & \multicolumn{1}{c}{\rlap{\rotatebox{55}{Common words}}} & \multicolumn{1}{c}{\rlap{\rotatebox{55}{Frequent words}}} & \multicolumn{1}{c}{\rlap{\rotatebox{55}{QA 1}}} & \multicolumn{1}{c}{\rlap{\rotatebox{55}{QA 2}}} & \multicolumn{1}{c}{\rlap{\rotatebox{55}{Avg.}}} \\
\midrule
\multirow{2}{*}{32K} & Uncompressed & 100.0 & 100.0 & 100.0 & 100.0 & 100.0 & 100.0 & 100.0 & 100.0 & 100.0 & 100.0 & 100.0 & 88.0 & 66.0 & 96.5 \\
 & \method & 100.0 & 100.0 & 100.0 & 100.0 & 100.0 & 100.0 & 99.0 & 100.0 & 100.0 & 100.0 & 100.0 & 80.0 & 68.0 & 95.9 \\
\midrule
\multirow{2}{*}{64K} & Uncompressed & 100.0 & 100.0 & 100.0 & 100.0 & 100.0 & 100.0 & 100.0 & 100.0 & 100.0 & 100.0 & 100.0 & 86.0 & 66.0 & 96.3 \\
 & \method & 100.0 & 100.0 & 100.0 & 100.0 & 100.0 & 100.0 & 99.5 & 100.0 & 100.0 & 100.0 & 100.0 & 78.0 & 62.0 & 95.3 \\
\midrule
\multirow{2}{*}{128K} & Uncompressed & 100.0 & 100.0 & 100.0 & 100.0 & 100.0 & 100.0 & 100.0 & 100.0 & 100.0 & 100.0 & 97.3 & 82.0 & 54.0 & 94.9 \\
 & \method & 100.0 & 100.0 & 100.0 & 100.0 & 100.0 & 98.0 & 100.0 & 100.0 & 99.6 & 96.8 & 98.7 & 82.0 & 60.0 & 95.0 \\
\midrule
\multirow{2}{*}{256K} & Uncompressed & 100.0 & 100.0 & 100.0 & 100.0 & 98.0 & 100.0 & 100.0 & 100.0 & 100.0 & 99.6 & 98.7 & 82.0 & 48.0 & 94.3 \\
 & \method & 100.0 & 100.0 & 100.0 & 100.0 & 88.0 & 68.0 & 93.5 & 99.5 & 96.8 & 96.6 & 100.0 & 68.0 & 50.0 & 89.3 \\
\bottomrule
\end{tabular}
\end{table}

%% file: tables/length_helmet.tex
\begin{table}[!htbp]
\centering
\scriptsize
\setlength{\tabcolsep}{6pt}
\caption{HELMET per category at each context length on Qwen3.5-4B, with \method\ at 4$\times$ compression ratio trained on 64K-token sequences. The 64K rows are the runs of Figure~\ref{fig:main}.}
\label{tab:length_helmet}
\begin{tabular}{llrrrrrrrr}
\toprule
Length & Method & Recall & RAG & Re-rank & Cite & LongQA & Summ. & ICL & Avg. \\
\midrule
\multirow{2}{*}{32K} & Uncompressed & 97.5 & 53.3 & 53.5 & 35.1 & 42.5 & 29.2 & 57.2 & 52.6 \\
 & \method & 100.0 & 65.8 & 40.2 & 13.6 & 36.7 & 19.5 & 81.6 & 51.1 \\
\midrule
\multirow{2}{*}{64K} & Uncompressed & 98.8 & 52.1 & 41.8 & 19.7 & 47.7 & 30.0 & 72.8 & 51.8 \\
 & \method & 99.5 & 64.0 & 32.2 & 5.5 & 42.4 & 21.9 & 84.8 & 50.1 \\
\midrule
\multirow{2}{*}{128K} & Uncompressed & 99.2 & 58.8 & 33.4 & 6.0 & 54.2 & 32.7 & 85.4 & 52.8 \\
 & \method & 99.5 & 60.6 & 24.6 & 2.8 & 45.6 & 19.5 & 86.0 & 48.4 \\
\bottomrule
\end{tabular}
\end{table}

%% file: main.bbl
\begin{thebibliography}{61}
\providecommand{\natexlab}[1]{#1}
\providecommand{\url}[1]{\texttt{#1}}
\expandafter\ifx\csname urlstyle\endcsname\relax
  \providecommand{\doi}[1]{doi: #1}\else
  \providecommand{\doi}{doi: \begingroup \urlstyle{rm}\Url}\fi

\bibitem[Zhuang et~al.(2025)Zhuang, Yu, Wu, Sun, Wang, Liu, Su, Shang, Liu, and Barsoum]{zhuang2025agenticlu}
Yufan Zhuang, Xiaodong Yu, Jialian Wu, Ximeng Sun, Ze~Wang, Jiang Liu, Yusheng Su, Jingbo Shang, Zicheng Liu, and Emad Barsoum.
\newblock Self-taught agentic long context understanding.
\newblock In \emph{Annual Meeting of the Association for Computational Linguistics (ACL)}, 2025.

\bibitem[Wang et~al.(2026{\natexlab{a}})Wang, Zhang, Zhang, Shang, Yang, Chen, and Yang]{wang2025loongrl}
Siyuan Wang, Gaokai Zhang, Li~Lyna Zhang, Ning Shang, Fan Yang, Dongyao Chen, and Mao Yang.
\newblock {LoongRL}: Reinforcement learning for advanced reasoning over long contexts.
\newblock In \emph{International Conference on Learning Representations (ICLR)}, 2026{\natexlab{a}}.

\bibitem[Yang et~al.(2024)Yang, Jimenez, Wettig, Lieret, Yao, Narasimhan, and Press]{yang2024sweagent}
John Yang, Carlos~E. Jimenez, Alexander Wettig, Kilian Lieret, Shunyu Yao, Karthik Narasimhan, and Ofir Press.
\newblock {SWE-agent}: Agent-computer interfaces enable automated software engineering.
\newblock In \emph{Conference on Neural Information Processing Systems (NeurIPS)}, 2024.

\bibitem[Wang et~al.(2025)Wang, Li, Song, Xu, Tang, Zhuge, Pan, Song, Li, Singh, Tran, Li, Ma, Zheng, Qian, Shao, Muennighoff, Zhang, Hui, Lin, Brennan, Peng, Ji, and Neubig]{wang2025openhands}
Xingyao Wang, Boxuan Li, Yufan Song, Frank~F. Xu, Xiangru Tang, Mingchen Zhuge, Jiayi Pan, Yueqi Song, Bowen Li, Jaskirat Singh, Hoang~H. Tran, Fuqiang Li, Ren Ma, Mingzhang Zheng, Bill Qian, Yanjun Shao, Niklas Muennighoff, Yizhe Zhang, Binyuan Hui, Junyang Lin, Robert Brennan, Hao Peng, Heng Ji, and Graham Neubig.
\newblock {OpenHands}: An open platform for {AI} software developers as generalist agents.
\newblock In \emph{International Conference on Learning Representations (ICLR)}, 2025.

\bibitem[{DeepSeek-AI}(2026{\natexlab{a}})]{deepseekai2026deepseekv4}
{DeepSeek-AI}.
\newblock {DeepSeek-V4}: Towards highly efficient million-token context intelligence.
\newblock \emph{arXiv preprint arXiv:2606.19348}, 2026{\natexlab{a}}.

\bibitem[{DeepSeek-AI}(2026{\natexlab{b}})]{deepseekai2026deepseekv41}
{DeepSeek-AI}.
\newblock {DeepSeek-V4.1-Flash}: Pushing the limits of {KV} cache compression.
\newblock \emph{arXiv preprint arXiv:2609.19969}, 2026{\natexlab{b}}.

\bibitem[Yuan et~al.(2025)Yuan, Gao, Dai, Luo, Zhao, Zhang, Xie, Wei, Wang, Xiao, Wang, Ruan, Zhang, Liang, and Zeng]{yuan2025nsa}
Jingyang Yuan, Huazuo Gao, Damai Dai, Junyu Luo, Liang Zhao, Zhengyan Zhang, Zhenda Xie, Yuxing Wei, Lean Wang, Zhiping Xiao, Yuqing Wang, Chong Ruan, Ming Zhang, Wenfeng Liang, and Wangding Zeng.
\newblock Native sparse attention: Hardware-aligned and natively trainable sparse attention.
\newblock In \emph{Annual Meeting of the Association for Computational Linguistics (ACL)}, 2025.

\bibitem[Lu et~al.(2025)Lu, Jiang, Liu, Du, Jiang, Hong, Liu, He, Yuan, Wang, Huang, Yuan, Xu, Xu, Lai, Chen, Zheng, Yan, Su, Wu, Zhang, Yang, Zhou, Zhang, and Qiu]{lu2025moba}
Enzhe Lu, Zhejun Jiang, Jingyuan Liu, Yulun Du, Tao Jiang, Chao Hong, Shaowei Liu, Weiran He, Enming Yuan, Yuzhi Wang, Zhiqi Huang, Huan Yuan, Suting Xu, Xinran Xu, Guokun Lai, Yanru Chen, Huabin Zheng, Junjie Yan, Jianlin Su, Yuxin Wu, Yutao Zhang, Zhilin Yang, Xinyu Zhou, Mingxing Zhang, and Jiezhong Qiu.
\newblock {MoBA}: Mixture of block attention for long-context {LLM}s.
\newblock In \emph{Conference on Neural Information Processing Systems (NeurIPS)}, 2025.

\bibitem[{DeepSeek-AI}(2025)]{deepseekai2025deepseekv32}
{DeepSeek-AI}.
\newblock {DeepSeek-V3.2}: Pushing the frontier of open large language models.
\newblock \emph{arXiv preprint arXiv:2512.02556}, 2025.

\bibitem[Li et~al.(2024)Li, Huang, Yang, Venkitesh, Locatelli, Ye, Cai, Lewis, and Chen]{li2024snapkv}
Yuhong Li, Yingbing Huang, Bowen Yang, Bharat Venkitesh, Acyr Locatelli, Hanchen Ye, Tianle Cai, Patrick Lewis, and Deming Chen.
\newblock {SnapKV}: {LLM} knows what you are looking for before generation.
\newblock In \emph{Conference on Neural Information Processing Systems (NeurIPS)}, 2024.

\bibitem[Kim et~al.(2025)Kim, Kim, Kwon, Lee, Yun, and Song]{kim2025kvzip}
Jang-Hyun Kim, Jinuk Kim, Sangwoo Kwon, Jae~W. Lee, Sangdoo Yun, and Hyun~Oh Song.
\newblock {KVzip}: Query-agnostic {KV} cache compression with context reconstruction.
\newblock In \emph{Conference on Neural Information Processing Systems (NeurIPS)}, 2025.

\bibitem[Zweiger et~al.(2026)Zweiger, Fu, Guo, and Kim]{zweiger2026attentionmatching}
Adam Zweiger, Xinghong Fu, Han Guo, and Yoon Kim.
\newblock Fast {KV} compaction via {Attention Matching}.
\newblock In \emph{International Conference on Machine Learning (ICML)}, 2026.

\bibitem[Cai et~al.(2025{\natexlab{a}})Cai, Xiao, Sun, Luo, Zhang, Wan, Li, Zhou, Chang, Gu, Dong, Anandkumar, Asi, and Hu]{cai2025rkv}
Zefan Cai, Wen Xiao, Hanshi Sun, Cheng Luo, Yikai Zhang, Ke~Wan, Yucheng Li, Yeyang Zhou, Li-Wen Chang, Jiuxiang Gu, Zhen Dong, Animashree Anandkumar, Abedelkadir Asi, and Junjie Hu.
\newblock {R-KV}: Redundancy-aware {KV} cache compression for reasoning models.
\newblock In \emph{Conference on Neural Information Processing Systems (NeurIPS)}, 2025{\natexlab{a}}.

\bibitem[Mao et~al.(2026)Mao, Lin, Huang, Xie, Fu, Zhuang, Han, and Chen]{mao2026triattention}
Weian Mao, Xi~Lin, Wei Huang, Yuxin Xie, Tianfu Fu, Bohan Zhuang, Song Han, and Yukang Chen.
\newblock {TriAttention}: Efficient long reasoning with trigonometric {KV} compression.
\newblock In \emph{International Conference on Machine Learning (ICML)}, 2026.

\bibitem[Wang et~al.(2026{\natexlab{b}})Wang, Qiu, Zhao, Qian, Yang, Zhang, Han, Ji, Savarese, Heinecke, and Wang]{wang2026randomattention}
Heng Wang, Jielin Qiu, Wenting Zhao, Cheng Qian, Liangwei Yang, Weizhi Zhang, Jiawei Han, Heng Ji, Silvio Savarese, Shelby Heinecke, and Huan Wang.
\newblock Random attention: Rethinking {KV} cache eviction for efficient reasoning.
\newblock \emph{arXiv preprint arXiv:2609.03430}, 2026{\natexlab{b}}.

\bibitem[Behnam et~al.(2025)Behnam, Fu, Zhao, Tsai, Yu, and Tumanov]{behnam2025rocketkv}
Payman Behnam, Yaosheng Fu, Ritchie Zhao, Po-An Tsai, Zhiding Yu, and Alexey Tumanov.
\newblock {RocketKV}: Accelerating long-context {LLM} inference via two-stage {KV} cache compression.
\newblock In \emph{International Conference on Machine Learning (ICML)}, 2025.

\bibitem[J{\'e}gou and Jeblick(2026)]{jegou2026kvzap}
Simon J{\'e}gou and Maximilian Jeblick.
\newblock {KVzap}: Fast, adaptive, and faithful {KV} cache pruning.
\newblock \emph{arXiv preprint arXiv:2601.07891}, 2026.

\bibitem[Nawrot et~al.(2024)Nawrot, {\L}a{\'n}cucki, Chochowski, Tarjan, and Ponti]{nawrot2024dmc}
Piotr Nawrot, Adrian {\L}a{\'n}cucki, Marcin Chochowski, David Tarjan, and Edoardo~M. Ponti.
\newblock Dynamic memory compression: Retrofitting {LLMs} for accelerated inference.
\newblock In \emph{International Conference on Machine Learning (ICML)}, 2024.

\bibitem[{\L}a{\'n}cucki et~al.(2025){\L}a{\'n}cucki, Staniszewski, Nawrot, and Ponti]{lancucki2025dms}
Adrian {\L}a{\'n}cucki, Konrad Staniszewski, Piotr Nawrot, and Edoardo~Maria Ponti.
\newblock Inference-time hyper-scaling with {KV} cache compression.
\newblock In \emph{Conference on Neural Information Processing Systems (NeurIPS)}, 2025.

\bibitem[Ahmad et~al.(2026)Ahmad, Ludwig, Majumdar, and Ginsburg]{nvidia2026openswetraces}
Wasi~Uddin Ahmad, Nikolai Ludwig, Somshubra Majumdar, and Boris Ginsburg.
\newblock {OPEN-SWE-TRACES}: Advancing dual-mode multilingual distillation for software engineering agents.
\newblock In \emph{Findings of the Association for Computational Linguistics: {EMNLP} 2026}, 2026.

\bibitem[Dao and Gu(2024)]{dao2024mamba2}
Tri Dao and Albert Gu.
\newblock Transformers are {SSM}s: Generalized models and efficient algorithms through structured state space duality.
\newblock In \emph{International Conference on Machine Learning (ICML)}, 2024.

\bibitem[Yang et~al.(2025)Yang, Kautz, and Hatamizadeh]{yang2025gateddeltanet}
Songlin Yang, Jan Kautz, and Ali Hatamizadeh.
\newblock Gated delta networks: Improving {Mamba2} with delta rule.
\newblock In \emph{International Conference on Learning Representations (ICLR)}, 2025.

\bibitem[Cai et~al.(2025{\natexlab{b}})Cai, Zhang, Gao, Liu, Li, Liu, Lu, Xiong, Dong, Hu, and Xiao]{cai2024pyramidkv}
Zefan Cai, Yichi Zhang, Bofei Gao, Yuliang Liu, Yucheng Li, Tianyu Liu, Keming Lu, Wayne Xiong, Yue Dong, Junjie Hu, and Wen Xiao.
\newblock {PyramidKV}: Dynamic {KV} cache compression based on pyramidal information funneling.
\newblock In \emph{Conference on Language Modeling (COLM)}, 2025{\natexlab{b}}.

\bibitem[Feng et~al.(2025)Feng, Lv, Cao, Xie, and Zhou]{feng2024adakv}
Yuan Feng, Junlin Lv, Yukun Cao, Xike Xie, and S.~Kevin Zhou.
\newblock {Ada-KV}: Optimizing {KV} cache eviction by adaptive budget allocation for efficient {LLM} inference.
\newblock In \emph{Conference on Neural Information Processing Systems (NeurIPS)}, 2025.

\bibitem[Xiao et~al.(2024)Xiao, Tian, Chen, Han, and Lewis]{xiao2024streamingllm}
Guangxuan Xiao, Yuandong Tian, Beidi Chen, Song Han, and Mike Lewis.
\newblock Efficient streaming language models with attention sinks.
\newblock In \emph{International Conference on Learning Representations (ICLR)}, 2024.

\bibitem[Hu et~al.(2022)Hu, Shen, Wallis, Allen-Zhu, Li, Wang, Wang, and Chen]{hu2022lora}
Edward~J. Hu, Yelong Shen, Phillip Wallis, Zeyuan Allen-Zhu, Yuanzhi Li, Shean Wang, Lu~Wang, and Weizhu Chen.
\newblock {LoRA}: Low-rank adaptation of large language models.
\newblock In \emph{International Conference on Learning Representations (ICLR)}, 2022.

\bibitem[Tillet et~al.(2019)Tillet, Kung, and Cox]{tillet2019triton}
Philippe Tillet, H.~T. Kung, and David Cox.
\newblock Triton: An intermediate language and compiler for tiled neural network computations.
\newblock In \emph{ACM SIGPLAN International Workshop on Machine Learning and Programming Languages (MAPL)}, 2019.

\bibitem[Dao et~al.(2022)Dao, Fu, Ermon, Rudra, and R{\'e}]{dao2022flashattention}
Tri Dao, Dan Fu, Stefano Ermon, Atri Rudra, and Christopher R{\'e}.
\newblock {FlashAttention}: Fast and memory-efficient exact attention with {IO}-awareness.
\newblock In \emph{Conference on Neural Information Processing Systems (NeurIPS)}, 2022.

\bibitem[Xiao et~al.(2025)Xiao, Tang, Zuo, Guo, Yang, Tang, Fu, and Han]{xiao2025duoattention}
Guangxuan Xiao, Jiaming Tang, Jingwei Zuo, Junxian Guo, Shang Yang, Haotian Tang, Yao Fu, and Song Han.
\newblock {DuoAttention}: Efficient long-context {LLM} inference with retrieval and streaming heads.
\newblock In \emph{International Conference on Learning Representations (ICLR)}, 2025.

\bibitem[Hinton et~al.(2015)Hinton, Vinyals, and Dean]{hinton2015distilling}
Geoffrey Hinton, Oriol Vinyals, and Jeff Dean.
\newblock Distilling the knowledge in a neural network.
\newblock \emph{arXiv preprint arXiv:1503.02531}, 2015.

\bibitem[{Qwen Team}(2025{\natexlab{a}})]{qwen2025qwen3instruct2507}
{Qwen Team}.
\newblock {Qwen3-4B-Instruct-2507}.
\newblock \url{https://huggingface.co/Qwen/Qwen3-4B-Instruct-2507}, 2025{\natexlab{a}}.

\bibitem[{Qwen Team}(2025{\natexlab{b}})]{yang2025qwen3}
{Qwen Team}.
\newblock {Qwen3} technical report.
\newblock \emph{arXiv preprint arXiv:2505.09388}, 2025{\natexlab{b}}.

\bibitem[{Qwen Team}(2026)]{qwen2026qwen35}
{Qwen Team}.
\newblock {Qwen3.5-4B}.
\newblock \url{https://huggingface.co/Qwen/Qwen3.5-4B}, 2026.

\bibitem[{NVIDIA}(2026)]{nvidia2026nemotron3nano4b}
{NVIDIA}.
\newblock {NVIDIA-Nemotron-3-Nano-4B}.
\newblock \url{https://huggingface.co/nvidia/NVIDIA-Nemotron-3-Nano-4B-BF16}, 2026.

\bibitem[Hsieh et~al.(2024)Hsieh, Sun, Kriman, Acharya, Rekesh, Jia, and Ginsburg]{hsieh2024ruler}
Cheng-Ping Hsieh, Simeng Sun, Samuel Kriman, Shantanu Acharya, Dima Rekesh, Fei Jia, and Boris Ginsburg.
\newblock {RULER}: What's the real context size of your long-context language models?
\newblock In \emph{Conference on Language Modeling (COLM)}, 2024.

\bibitem[Yen et~al.(2025)Yen, Gao, Hou, Ding, Fleischer, Izsak, Wasserblat, and Chen]{yen2025helmet}
Howard Yen, Tianyu Gao, Minmin Hou, Ke~Ding, Daniel Fleischer, Peter Izsak, Moshe Wasserblat, and Danqi Chen.
\newblock {HELMET}: How to evaluate long-context models effectively and thoroughly.
\newblock In \emph{International Conference on Learning Representations (ICLR)}, 2025.

\bibitem[Bai et~al.(2024)Bai, Lv, Zhang, Lyu, Tang, Huang, Du, Liu, Zeng, Hou, Dong, Tang, and Li]{bai2024longbench}
Yushi Bai, Xin Lv, Jiajie Zhang, Hongchang Lyu, Jiankai Tang, Zhidian Huang, Zhengxiao Du, Xiao Liu, Aohan Zeng, Lei Hou, Yuxiao Dong, Jie Tang, and Juanzi Li.
\newblock {LongBench}: A bilingual, multitask benchmark for long context understanding.
\newblock In \emph{Annual Meeting of the Association for Computational Linguistics (ACL)}, 2024.

\bibitem[Hendrycks et~al.(2021)Hendrycks, Burns, Kadavath, Arora, Basart, Tang, Song, and Steinhardt]{hendrycks2021math}
Dan Hendrycks, Collin Burns, Saurav Kadavath, Akul Arora, Steven Basart, Eric Tang, Dawn Song, and Jacob Steinhardt.
\newblock Measuring mathematical problem solving with the {MATH} dataset.
\newblock In \emph{Conference on Neural Information Processing Systems (NeurIPS), Datasets and Benchmarks Track}, 2021.

\bibitem[Lightman et~al.(2024)Lightman, Kosaraju, Burda, Edwards, Baker, Lee, Leike, Schulman, Sutskever, and Cobbe]{lightman2023letsverify}
Hunter Lightman, Vineet Kosaraju, Yuri Burda, Harrison Edwards, Bowen Baker, Teddy Lee, Jan Leike, John Schulman, Ilya Sutskever, and Karl Cobbe.
\newblock Let's verify step by step.
\newblock In \emph{International Conference on Learning Representations (ICLR)}, 2024.

\bibitem[Jain et~al.(2025)Jain, Han, Gu, Li, Yan, Zhang, Wang, Solar-Lezama, Sen, and Stoica]{jain2024livecodebench}
Naman Jain, King Han, Alex Gu, Wen-Ding Li, Fanjia Yan, Tianjun Zhang, Sida Wang, Armando Solar-Lezama, Koushik Sen, and Ion Stoica.
\newblock {LiveCodeBench}: Holistic and contamination free evaluation of large language models for code.
\newblock In \emph{International Conference on Learning Representations (ICLR)}, 2025.

\bibitem[Kim et~al.(2026)Kim, Han, and Yun]{kim2026fastkvzip}
Jang-Hyun Kim, Dongyoon Han, and Sangdoo Yun.
\newblock Fast {KVzip}: Efficient and accurate {LLM} inference with gated {KV} eviction.
\newblock In \emph{Conference on Neural Information Processing Systems (NeurIPS)}, 2026.

\bibitem[{Kimi Team}(2026)]{kimiteam2026kimik3}
{Kimi Team}.
\newblock {Kimi K3}: Open frontier intelligence.
\newblock \emph{arXiv preprint arXiv:2607.24653}, 2026.

\bibitem[{Z.ai}(2026)]{zai2026glm53flash}
{Z.ai}.
\newblock {GLM-5.3-Flash}.
\newblock \url{https://huggingface.co/zai-org/GLM-5.3-Flash}, 2026.

\bibitem[Qiu et~al.(2026)Qiu, Wang, Li, Li, Xu, Wang, Zhang, Men, Mao, Zhang, Zhou, Luo, Huang, Lian, Huang, Chen, Zhang, Xu, Wang, Chen, Wang, Jiang, Yuan, Sun, Jin, Zhang, Wang, Ren, Wang, Zhang, Dong, Cao, Ma, Mao, Zheng, and Liu]{qiu2026qwen38next}
Zihan Qiu, Zekun Wang, Xiao Li, Yanpeng Li, Yang Xu, Yixuan Wang, Huaqing Zhang, Rui Men, Bochao Mao, Chengruidong Zhang, Fan Zhou, Hao Luo, Haofeng Huang, Haoran Lian, Haoyan Huang, Hongqing Chen, Jianwei Zhang, Jing Xu, Junjie Wang, Langshi Chen, Liangyu Wang, Linlang Jiang, Man Yuan, Minmin Sun, Peng Jin, Siqi Zhang, Siyu Wang, Xingzhang Ren, Yakai Wang, Yi~Zhang, Yiming Dong, Yizhong Cao, Yubo Ma, Yunfei Mao, Bo~Zheng, and Dayiheng Liu.
\newblock On the design of {Qwen3.8-Next} architecture: Evaluation, efficiency, and training stability.
\newblock \emph{arXiv preprint arXiv:2608.30320}, 2026.

\bibitem[Zhu et~al.(2026)Zhu, Yi, Cheng, Lv, Liu, Ying, Ma, and Dong]{zhu2026periodic}
Xingyu Zhu, Pu~(Luke) Yi, Ziheng Cheng, Ang Lv, Jing Liu, Lexing Ying, Yiyuan Ma, and Xin Dong.
\newblock Periodic weak spots: Phase sensitivity from chunked {KV}-cache compression.
\newblock \emph{arXiv preprint arXiv:2609.36322}, 2026.

\bibitem[Zhang et~al.(2023)Zhang, Sheng, Zhou, Chen, Zheng, Cai, Song, Tian, R{\'e}, Barrett, Wang, and Chen]{zhang2023h2o}
Zhenyu Zhang, Ying Sheng, Tianyi Zhou, Tianlong Chen, Lianmin Zheng, Ruisi Cai, Zhao Song, Yuandong Tian, Christopher R{\'e}, Clark Barrett, Zhangyang Wang, and Beidi Chen.
\newblock {H2O}: Heavy-hitter oracle for efficient generative inference of large language models.
\newblock In \emph{Conference on Neural Information Processing Systems (NeurIPS)}, 2023.

\bibitem[Tang et~al.(2025)Tang, Lin, Lin, Han, Ke, Hong, Yao, and Wang]{tang2024razorattention}
Hanlin Tang, Yang Lin, Jing Lin, Qingsen Han, Danning Ke, Shikuan Hong, Yiwu Yao, and Gongyi Wang.
\newblock {RazorAttention}: Efficient {KV} cache compression through retrieval heads.
\newblock In \emph{International Conference on Learning Representations (ICLR)}, 2025.

\bibitem[Fu et~al.(2025)Fu, Cai, Asi, Xiong, Dong, and Xiao]{fu2025headkv}
Yu~Fu, Zefan Cai, Abedelkadir Asi, Wayne Xiong, Yue Dong, and Wen Xiao.
\newblock Not all heads matter: A head-level {KV} cache compression method with integrated retrieval and reasoning.
\newblock In \emph{International Conference on Learning Representations (ICLR)}, 2025.

\bibitem[Zhao et~al.(2026)Zhao, Zhou, Su, Xiao, Li, Li, Zhang, Zhao, Li, Huang, Sun, Han, and Liu]{zhao2025infllmv2}
Weilin Zhao, Zihan Zhou, Zhou Su, Chaojun Xiao, Yuxuan Li, Yanghao Li, Yudi Zhang, Weilun Zhao, Zhen Li, Yuxiang Huang, Ao~Sun, Xu~Han, and Zhiyuan Liu.
\newblock {InfLLM-V2}: Dense-sparse switchable attention for seamless short-to-long adaptation.
\newblock In \emph{International Conference on Learning Representations (ICLR)}, 2026.

\bibitem[Tang et~al.(2024)Tang, Zhao, Zhu, Xiao, Kasikci, and Han]{tang2024quest}
Jiaming Tang, Yilong Zhao, Kan Zhu, Guangxuan Xiao, Baris Kasikci, and Song Han.
\newblock {QUEST}: Query-aware sparsity for efficient long-context {LLM} inference.
\newblock In \emph{International Conference on Machine Learning (ICML)}, 2024.

\bibitem[Ribar et~al.(2024)Ribar, Chelombiev, Hudlass-Galley, Blake, Luschi, and Orr]{ribar2024sparq}
Luka Ribar, Ivan Chelombiev, Luke Hudlass-Galley, Charlie Blake, Carlo Luschi, and Douglas Orr.
\newblock Sparq attention: Bandwidth-efficient {LLM} inference.
\newblock In \emph{International Conference on Machine Learning (ICML)}, 2024.

\bibitem[Sun et~al.(2025)Sun, Chang, Bao, Zheng, Zheng, Liu, Dong, Chi, and Chen]{sun2025shadowkv}
Hanshi Sun, Li-Wen Chang, Wenlei Bao, Size Zheng, Ningxin Zheng, Xin Liu, Harry Dong, Yuejie Chi, and Beidi Chen.
\newblock {ShadowKV}: {KV} cache in shadows for high-throughput long-context {LLM} inference.
\newblock In \emph{International Conference on Machine Learning (ICML)}, 2025.

\bibitem[Huang et~al.(2026)Huang, Wang, Han, Zhao, Su, Sun, Lyu, Zhao, Wang, Xiao, Han, and Liu]{huang2025nosa}
Yuxiang Huang, Pengjie Wang, Jicheng Han, Weilin Zhao, Zhou Su, Ao~Sun, Hongya Lyu, Hengyu Zhao, Yudong Wang, Chaojun Xiao, Xu~Han, and Zhiyuan Liu.
\newblock {NOSA}: Native and offloadable sparse attention.
\newblock In \emph{Conference on Empirical Methods in Natural Language Processing (EMNLP)}, 2026.

\bibitem[Fu et~al.(2026)Fu, Xiao, Dong, Han, and Villa]{fu2026sparda}
Yaosheng Fu, Guangxuan Xiao, Xin Dong, Song Han, and Oreste Villa.
\newblock {SparDA}: Sparse decoupled attention for efficient long-context {LLM} inference.
\newblock In \emph{Conference on Neural Information Processing Systems (NeurIPS)}, 2026.

\bibitem[Huang et~al.(2025)Huang, Yuan, Han, Xiao, and Liu]{huang2024locret}
Yuxiang Huang, Binhang Yuan, Xu~Han, Chaojun Xiao, and Zhiyuan Liu.
\newblock {Locret}: Enhancing eviction in long-context {LLM} inference with trained retaining heads on consumer-grade devices.
\newblock \emph{Transactions on Machine Learning Research}, 2025.

\bibitem[Zhang et~al.(2025)Zhang, Liu, Xiao, Shao, Ye, and Dou]{zhang2025beacon}
Peitian Zhang, Zheng Liu, Shitao Xiao, Ninglu Shao, Qiwei Ye, and Zhicheng Dou.
\newblock Long context compression with activation beacon.
\newblock In \emph{International Conference on Learning Representations (ICLR)}, 2025.

\bibitem[Mohtashami and Jaggi(2023)]{mohtashami2023landmark}
Amirkeivan Mohtashami and Martin Jaggi.
\newblock Random-access infinite context length for transformers.
\newblock In \emph{Conference on Neural Information Processing Systems (NeurIPS)}, 2023.

\bibitem[Mu et~al.(2023)Mu, Li, and Goodman]{mu2023gist}
Jesse Mu, Xiang Li, and Noah Goodman.
\newblock Learning to compress prompts with gist tokens.
\newblock In \emph{Conference on Neural Information Processing Systems (NeurIPS)}, 2023.

\bibitem[Li et~al.(2026)Li, McLeish, Chen, Kalra, Chen, Gazizov, Morisetty, Kailkhura, Menon, Liu, Bartoldson, Goldstein, Lotfi, Goldblum, and Izmailov]{li2026lclm}
Ang Li, Sean McLeish, Haozhe Chen, Nimit Kalra, Zaiqian Chen, Artem Gazizov, Venkata Anoop Suhas~Kumar Morisetty, Bhavya Kailkhura, Harshitha Menon, Zhuang Liu, Brian~R. Bartoldson, Tom Goldstein, Sanae Lotfi, Micah Goldblum, and Pavel Izmailov.
\newblock End-to-end context compression at scale.
\newblock \emph{arXiv preprint arXiv:2606.09659}, 2026.

\bibitem[Pang et~al.(2022)Pang, Parrish, Joshi, Nangia, Phang, Chen, Padmakumar, Ma, Thompson, He, and Bowman]{pang2022quality}
Richard~Yuanzhe Pang, Alicia Parrish, Nitish Joshi, Nikita Nangia, Jason Phang, Angelica Chen, Vishakh Padmakumar, Johnny Ma, Jana Thompson, He~He, and Samuel~R. Bowman.
\newblock {QuALITY}: Question answering with long input texts, yes!
\newblock In \emph{Conference of the North American Chapter of the Association for Computational Linguistics (NAACL)}, 2022.

\bibitem[Devoto et~al.(2025)Devoto, Jeblick, and J{\'e}gou]{devoto2025expectedattention}
Alessio Devoto, Maximilian Jeblick, and Simon J{\'e}gou.
\newblock Expected attention: {KV} cache compression by estimating attention from future queries distribution.
\newblock \emph{arXiv preprint arXiv:2510.00636}, 2025.

\end{thebibliography}
